\PassOptionsToPackage{table,xcdraw}{xcolor}
\documentclass[10pt,twocolumn,letterpaper]{article}

\usepackage{cvpr}              

\usepackage{natbib}
\usepackage{booktabs}

\usepackage{array}
\usepackage{multirow}
\newlength{\dashlinedash}
\newlength{\dashlinegap}
\newcommand{\hdashline}{%
  \noalign{\hbox to \linewidth{%
    \vrule width .5\dashlinedash height \arrayrulewidth depth 0pt
    \hskip .5\dashlinegap
    \xleaders\hbox{%
      \hskip .5\dashlinegap
      \vrule width \dashlinedash height \arrayrulewidth depth 0pt
      \hskip .5\dashlinegap
    }\hfil
    \hskip .5\dashlinegap
    \vrule width .5\dashlinedash height \arrayrulewidth depth 0pt
  }}%
}
\usepackage{soul} 

\definecolor{cMint}{HTML}{DFF0EE}   
\definecolor{cIndigo}{HTML}{E2E1FF} 
\definecolor{cPurple}{HTML}{EEE9F7} 

\definecolor{cMintDark}{HTML}{4AA39B} 

\definecolor{cIndigoGrad}{HTML}{7B77FF} 

\newcommand{\best}[1]{{\setlength{\fboxsep}{2pt}\colorbox{cIndigoGrad!40}{{#1}}}}
\newcommand{\second}[1]{{\setlength{\fboxsep}{2pt}\colorbox{cIndigoGrad!18}{#1}}}
\newcommand{\third}[1]{{\setlength{\fboxsep}{2pt}\colorbox{cIndigoGrad!8}{#1}}}

\definecolor{cvprblue}{rgb}{0.21,0.49,0.74}
\usepackage[pagebackref,breaklinks,colorlinks,allcolors=cvprblue]{hyperref}

\def\confName{CVPR}
\def\confYear{2027}

\title{See as I Move, Move as I See: World Modeling with Human Motion}

\author{Jungbin Cho\textsuperscript{1}\thanks{Partially conducted during internship at LG AI Research.}, Minsu Kim\textsuperscript{2}, Yiming Huang\textsuperscript{1}, Jiho Park\textsuperscript{3,4}, Sihaeng Lee\textsuperscript{5}\\
Seung Hwan Kim\textsuperscript{5}, Jinhyung Kim\textsuperscript{5}\thanks{Corresponding authors.}, Lingjie Liu\textsuperscript{1}\footnotemark[2]\\
\textsuperscript{1}University of Pennsylvania \quad \textsuperscript{2}Yonsei University \quad \textsuperscript{3}Korea Advanced Institute of Science \& Technology\\
\textsuperscript{4}Carnegie Mellon University \quad \textsuperscript{5}LG AI Research\\[0.25em]
}

\definecolor{taskBlue}{HTML}{7499C9}
\definecolor{taskPurple}{HTML}{9B86C9}
\definecolor{taskGreen}{HTML}{88A653}

\let\oldtwocolumn\twocolumn
\renewcommand\twocolumn[1][]{%
    \oldtwocolumn[{#1}{%
        \centering
        \captionsetup{type=figure}
        \includegraphics[width=0.99\textwidth]{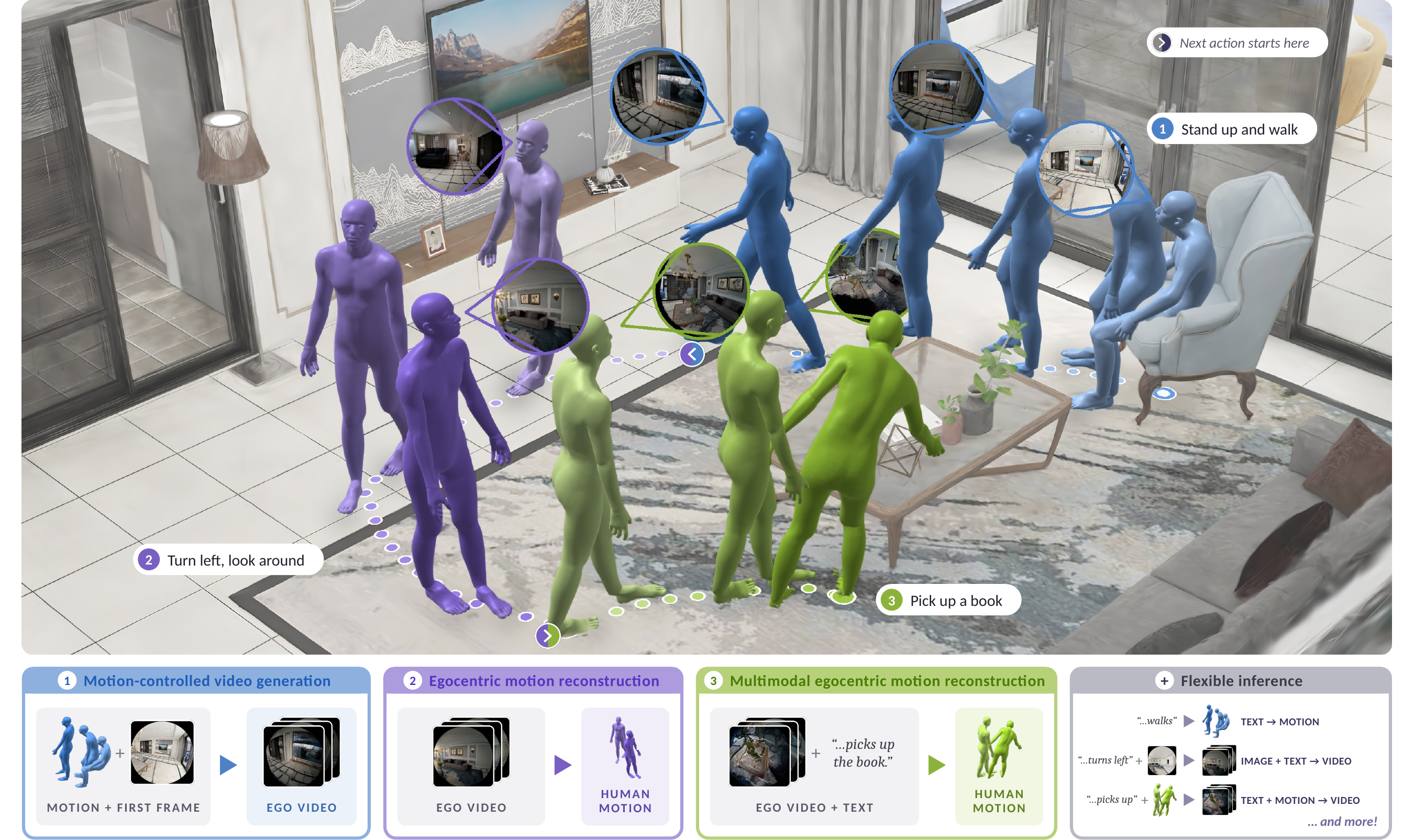}
        \caption{
        \textbf{SeeMo} unifies egocentric vision and 3D human motion, enabling
        \textcolor{taskBlue}{\textbf{(1)}} motion-controlled video generation,
        \textcolor{taskPurple}{\textbf{(2)}} egocentric motion reconstruction,
        \textcolor{taskGreen}{\textbf{(3)}} video-and-text-guided motion reconstruction,
        and \textbf{(4)} flexible multimodal inference in a single framework.
        \label{fig:teaser}
        }
          \par\vspace{10pt} 
    }]
}

\begin{document}
\vspace{-2pt}
\maketitle
\let\twocolumn\oldtwocolumn  

\begin{abstract}Human motion and egocentric vision are inherently coupled, allowing humans to anticipate what they see from how they move, and infer how they move from what they see.
Yet existing approaches largely model these two directions separately, overlooking their reciprocal dependencies.
 In this paper, we introduce \textbf{SeeMo}, a human motion world model that unifies motion-conditioned future video generation (See as I Move) and 3D motion reconstruction from egocentric video (Move as I See).
Our key insight is that these complementary capabilities can emerge by learning only how independently pretrained video and motion generators interact, without jointly retraining them.
To this end, we propose \textbf{Visuomotor Bridges} (VMBs), a bidirectional conditioning mechanism that connects frozen generators through joint attention, allowing either modality to serve as a condition or generation target while mutually exchanging information.
Furthermore, VMB exploits temporal correspondence through \textbf{Temporally Local Grouped (TLG) Attention}, improving both performance and computational efficiency.
By keeping both generators frozen, SeeMo preserves their pretrained generative priors and retains their original conditioning capabilities, enabling flexible inference pipelines such as text-guided motion reconstruction without additional training.
Extensive experiments show that SeeMo achieves 6.6\% lower PA-MPJPE than the strongest GT camera conditioned baseline without requiring camera trajectories, while reducing motion conditioned video FVD by 28.9\% compared with EgoControl. \href{https://lgai-research.github.io/SeeMo}{Project Website}.
\end{abstract}
\vspace{-5pt}
\section{Introduction}
\label{sec:intro}
Our movement changes \textit{what we see}, and what we see reveals \textit{how we move}. For example, reaching out brings our hands into view, while the resulting visual changes provide cues about our own motion. Humans are well known to actively exploit this reciprocal relationship in both directions: internal forward models anticipate the future visual observations of our movements \citep{Shadmehr2010ErrorCS}, while information from our perception enables us to estimate our own self motion \citep{warren1988direction}.

\begin{figure}[t!]
\begin{center}
    \centering
    \includegraphics[width=0.48\textwidth]{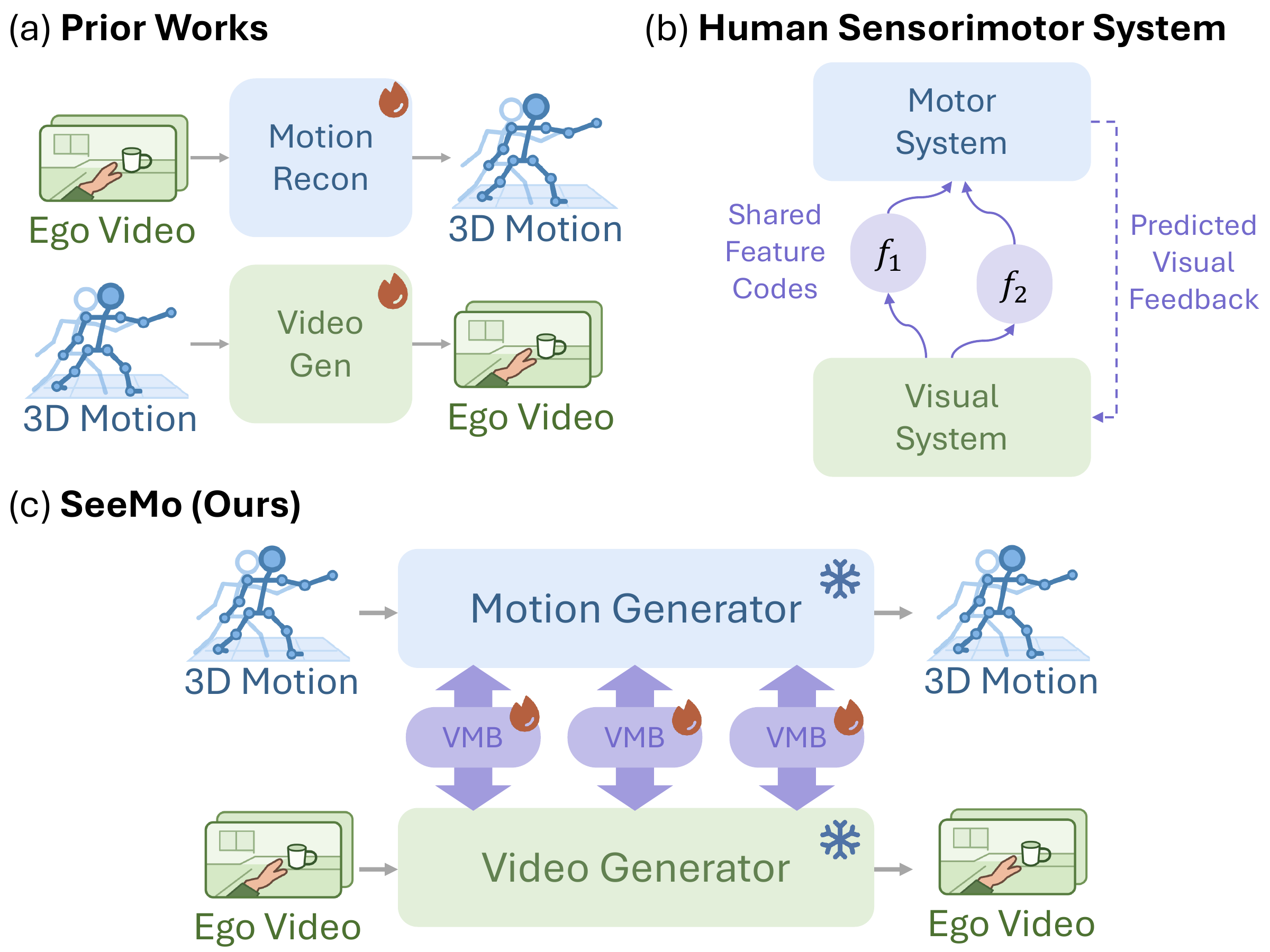}

\caption{\textbf{Concept of SeeMo.}
(a) Prior methods train seperate models for each tasks.
(b) Studies suggest that for humans, perception and action share underlying representations that mutually inform and constrain each other. (c) Inspired by these findings, SeeMo introduces a Visuomotor Bridge (VMB) that enables bidirectional communication between frozen video and motion generators, unifying both tasks within a single framework.}
\vspace{-20pt}
    \label{fig:concept}
\end{center}%
\end{figure}

Recent works have sought to mimic these capabilities, yet they model each direction in isolation (Fig.~\ref{fig:concept}.a), focusing either on motion conditioned egocentric video generation~\citep{bai2025peva,egocontrol} or human motion reconstruction from  observations~\citep{egoego,uniegomotion,Reviv}.
However, cognitive and neuroscientific studies suggest that perception and action are not merely predictive of each other, but are deeply intertwined (Fig.~\ref{fig:concept}.b) through shared sensorimotor representations and coupled cortical circuits~\citep{TEC,Hommel2019TheoryOE, Bougou,LEINWEBER20171420,KELLER2012809}.
These findings motivate a unified framework that goes beyond learning two separate tasks, allowing visual and motion representations to bidirectionally inform and constrain each other.

Recent advances in generative models and large scale data provide a promising foundation for realizing such a framework.
Video models~\citep{nvidia2026cosmos3,nvidia2025cosmospredict2} generate high quality visuals conditioned on text or images, while text-to-motion models~\citep{kimodo2026, zhao2026ardy} learn diverse human motion dynamics from high quality large scale mocap data such as BONES-SEED.
Despite their strong generative capabilities, these models are developed independently, without explicitly learning how egocentric vision and human motion interact. The key question, therefore, is whether and how we can bridge these pretrained models to communicate seamlessly, without sacrificing their individual capabilities.


In this paper, we introduce \textbf{SeeMo}, a unified human motion world model for both 3D human motion reconstruction from egocentric video and motion-conditioned future video generation.
Our key insight is that these complementary capabilities can emerge by \textit{learning only how pretrained video and motion generators communicate}, without retraining the generators themselves.
Specifically, we propose \textbf{Visuomotor Bridges (VMBs)}, a set of shared attention layers that establish bidirectional information exchange between the two frozen generators to mimic shared sensorimotor representations of humans (Fig.~\ref{fig:concept}.c).
By exploiting the natural frame-by-frame correspondence between visual observations and body motion, VMB applies \textbf{Temporally Local Grouped (TLG) Attention}, which masks and groups multimodal tokens within local windows, increasing both performance and computational efficiency.


Our design offers two key advantages.
First, by freezing both generators and training only VMBs, SeeMo preserves their rich generative priors and native conditioning capabilities, enabling flexible inference pipelines such as text-guided motion reconstruction without additional training.
Second, by jointly learning the reciprocal relationship between visual observations and human motion, VMBs allow the two tasks to reinforce each other, improving performance over training either direction independently.

Our experiments demonstrate the benefits of this unified approach in both directions.
For motion reconstruction, SeeMo requires no camera trajectories yet achieves better local pose accuracy than UniEgoMotion even with GT cameras and video (5.92 vs.\ 6.34\, PA-MPJPE).
The same framework also improves motion-conditioned video generation, reducing FVD by 28.9\% over EgoControl, while retaining the flexibility to leverage text for more accurate motion reconstruction.
Further ablations validate the effectiveness of bidirectional communication and temporally local attention.



In summary, our contributions are threefold:
\begin{itemize}
    \item We introduce \textbf{SeeMo}, a unified framework that models the coupling between egocentric video and 3D full-body motion to jointly perform motion reconstruction and visual prediction.
    \item We propose \textbf{Visuomotor Bridges (VMBs)}, a set of trainable layers with temporally local grouped attention that bidirectionally connect pretrained video and motion models without modifying their frozen weights.
    \item We achieve state-of-the-art performance on both video-to-motion and motion-to-video tasks with a single framework, while VMB enables flexible inference capabilities such as text-guided motion reconstruction.
\end{itemize}
\section{Related Work}
\label{sec:related_work}

\paragraph{Video World Models.}
World models~\citep{ha2018world} aim to predict how an environment evolves in response to an agent's actions.
As modeling the complete physical state of the world is infeasible, existing approaches learn dynamics over visual observations or compact latent representations~\citep{maes2026leworldmodel,vjepa_2,hafner2019dream,nam2026causaljepalearningworldmodels}.
Here, we focus on generative video world models~\citep{nvidia2025cosmospredict2,nvidia2026cosmos3, gao2026dreamdojo}, which predict future RGB frames conditioned on observed frames and control signals.
These signals range from camera trajectories for viewpoint-controlled generation~\citep{he2024cameractrl,wang2024motionctrl,xu2024camco} to embodied robot actions for predicting the visual consequences of physical interactions~\citep{nvidia2026gr00t2,ye2026worldactionmodelszeroshot,li2026wholebodywamgeneralizingpretrainedworldaction,mereu2025generative}.
More closely related to our setting, recent works have explored human motion-conditioned egocentric video generation, using hand motions~\citep{kim2026dwm,tu2026playerone} or full-body poses~\citep{egocontrol,bai2025peva} as conditioning actions.
While most methods focus on motion-to-video generation, EgoTwin~\citep{xiu2026egotwin} jointly trains video and motion generators for text-conditioned synthesis.
In contrast, SeeMo connects frozen generators through temporally local Visuomotor Bridges to enable both reconstruction and generation.
Unlike concurrent EgoGeneralist~\citep{jin2026egogeneralistunifyingegocentricactionvideo}, SeeMo focuses on full-body rather than hand motion.

\vspace{-4pt}

\paragraph{Human Motion Generation.}
HumanML3D~\citep{guo2022generating}, a dataset of text-annotated 3D human motions, has spurred substantial progress in text-to-motion generation.
Subsequent works have explored diverse generative approaches, including diffusion models~\citep{tevet2022human}, masked motion modeling~\citep{pinyoanuntapong2024mmm,guo2024momask}, and their combinations~\citep{discord}.
More recently, the increasing availability of large-scale motion datasets, such as BONES-SEED, has enabled larger motion generation models~\citep{kimodo2026,zhao2026ardy,hymotion2025,bu2026movenszero,fan2025zerozeroshotmotiongeneration,fan2025go}, highlighting the potential of large-scale human motion pretraining, followed by adaptation~\cite{cho2026sceneadaptsceneawareadaptationhuman, shafir2024human,xie2024omnicontrol,yi2024tesmo,
zhong2024smoodi}.
While motion capture datasets provide high-quality 3D motion supervision, they typically lack synchronized egocentric videos and scene observations.
Conversely, multimodal datasets such as Nymeria~\citep{ma2024nymeriamassivecollectionmultimodal} and Ego-Exo4D~\citep{egoexo4d} provide rich visual observations, but their 3D motion annotations often rely on estimation or optimization rather than direct motion capture.
Recent efforts such as NymeriaPlus~\citep{nymeriaplus} improve motion quality through optimization, yet obtaining accurate 3D motion ground truth paired with egocentric observations remains challenging.
Our work leverages motion priors learned from large-scale motion data and connects them to visual dynamics through a learned visuomotor coupling mechanism.

\vspace{-4pt}

\paragraph{Egocentric Human Motion Reconstruction.}
Early approaches reconstruct human motion from sparse head and hand tracking signals~\citep{shin2026egomdm,flag,dai2024hmd,jiang2022avatarposer,jiang2024egoposer,zheng2023realistic}, or additional wearable sensors~\citep{wang2025ego4o}.
Vision-based methods often employ downward facing fisheye or multi-view head mounted cameras to directly observe body parts~\citep{tome2019xr,xu2019mo,deshmukh20263dpsm,li2026egoposeformer,wang2021estimating}.
More recently, generative approaches have explored motion reconstruction from front facing egocentric videos~\citep{egoego,egoallo,guzov2025hmd,uniegomotion, hwang2026egoforcerobustonlineegocentric}.
However, these methods often rely on estimated camera trajectories or additional 3D scene information.
While ReViV~\citep{Reviv} reconstructs motion directly from monocular egocentric video, it does not model the reverse motion-to-video direction.
In contrast, SeeMo unifies both directions without requiring explicit camera trajectories.
\begin{figure*}[t!]
\begin{center}
    \centering
    \definecolor{seemoVideo}{HTML}{F2F5E3}
    \definecolor{seemoMotion}{HTML}{E0ECFA}
    \definecolor{seemoBridge}{HTML}{E8E6FE}
    \setlength{\fboxsep}{1.5pt}
    \includegraphics[width=0.99\textwidth]{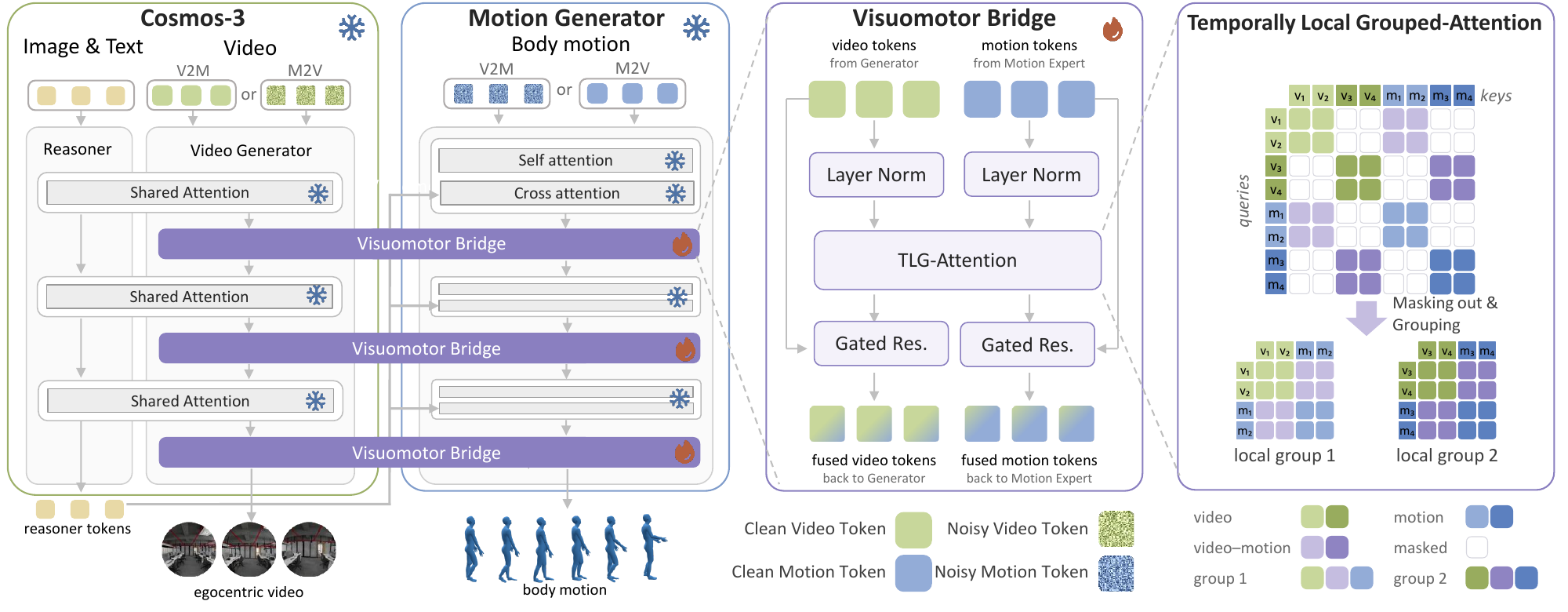}
    \captionof{figure}{\textbf{Overview of SeeMo.}
    SeeMo connects a pretrained
    \colorbox{seemoVideo}{Video Generator (Cosmos-3)} and a pretrained
    \colorbox{seemoMotion}{Motion Generator}(Sec.~\ref{subsec:human_motion_pretraining}) through trainable
    \colorbox{seemoBridge}{Visuomotor Bridges (VMBs)} (Sec.~\ref{subsec:modality_bridge}).
    We freeze both generators and train the bridges jointly on
    video-to-motion (V2M) and motion-to-video (M2V).
    Each bridge uses
    \colorbox{seemoBridge}{Temporally Local Grouped (TLG) Attention}
    to group temporally aligned video and motion tokens and apply
    bidirectional joint attention within each group. }    \vspace{-10pt}

    \label{fig:overview}
\end{center}%
\end{figure*}
\vspace{-5pt}


\section{Preliminaries}
\label{sec:Preliminaries}


\paragraph{Video World Models.}
We adopt Cosmos3-Edge~\cite{nvidia2026cosmos3}, a 4B Mixture-of-Transformers (MoT) model comprising an autoregressive Reasoner and a flow-based Video Generator.
Let $\mathbf{V} = \{\mathbf{I}_t\}_{t=0}^{T-1}$ denote a video sequence with initial frame $\mathbf{I}_0$, and $\mathbf{y}$ denote a text prompt.
The Reasoner processes text $\mathbf{y}$ and optionally the initial image $\mathbf{I}_0$, while the Video Generator operates on video latents.
We adapt Cosmos3-Edge on NymeriaPlus using LoRA~\cite{hu2021lora} and freeze the adapted model during VMB training.
Further details are provided in supplementary Sec.~\ref{sec:cosmos3_finetuning_details}.

\paragraph{Motion Representation.}
We adopt the 283D UniEgoMotion~\cite{uniegomotion} representation based on the SOMA-30 skeleton~\cite{soma2026}.
A human motion sequence is denoted by $\mathbf{M} = \{\mathbf{m}_t\}_{t=0}^{T-1}$, where each frame $\mathbf{m}_t \in \mathbb{R}^{283}$ consists of 30 joints represented by 6D rotations and 3D positions in a head-canonical frame (270D), relative canonical-frame transformations (9D), and foot-contact indicators (4D).
We additionally use centered neutral joint positions $\mathbf{S} \in \mathbb{R}^{30 \times 3}$ to encode body shape.


\paragraph{Problem Formulation.}
We aim to model the reciprocal relationship between human motion and its egocentric visual observations.
Our primary tasks are egocentric video-to-motion reconstruction (V2M), $\mathbf{V} \rightarrow \mathbf{M}$, and motion-conditioned egocentric video generation (M2V), $(\mathbf{I}_0, \mathbf{M}) \rightarrow \mathbf{V}$.
As only the VMBs are trained for M2V and V2M, SeeMo preserves the native conditioning capabilities of its pretrained generators, including text-to-motion $\mathbf{y} \rightarrow \mathbf{M}$, text-and-image-to-motion $(\mathbf{y}, \mathbf{I}_0) \rightarrow \mathbf{M}$, and text-and-image-to-video $(\mathbf{y}, \mathbf{I}_0) \rightarrow \mathbf{V}$ generation.
The unified framework further enables flexible multimodal inference, such as text-guided motion reconstruction $(\mathbf{V}, \mathbf{y}) \rightarrow \mathbf{M}$ and image-guided motion reconstruction $(\mathbf{V}, \mathbf{I}_0) \rightarrow \mathbf{M}$, where $\mathbf{I}_0$ is processed by the Reasoner.

\section{SeeMo: World Modeling Human Motion}
\label{sec:method}

The overview of SeeMo is illustrated in Fig.~\ref{fig:overview}.
SeeMo connects a Video Generator and a Motion Generator, through our proposed \textbf{Visuomotor Bridges (VMBs)}.
We first pretrain a Motion Generator using large mocap data (\S~\ref{subsec:human_motion_pretraining}), then freeze both generators and train VMBs jointly on V2M and M2V objectives to enable bidirectional generation between human motion and egocentric video (\S~\ref{subsec:modality_bridge}). Implementation details can be found in supplementary Sec.~\ref{sec:supp_implementation_detail}.

\subsection{Human Motion Generation Pretraining}
\label{subsec:human_motion_pretraining}
To leverage large scale motion capture data, we first pretrain a flow based Motion Generator on text-to-motion and text-and-image-to-motion generation tasks. 

\paragraph{Architecture.}
Our Motion Generator is a dedicated generative motion branch conditioned on the pretrained Reasoner.
The Motion Generator consists of seven Transformer blocks, each comprising motion self-attention, cross-attention to the frozen Reasoner's final hidden representations, and a feed-forward network.
Each motion frame $\mathbf{m}_t$ is projected into the model's hidden dimension, while body shape $\mathbf{S}$ is encoded as a separate conditioning token.
We incorporate the noise level through an additive timestep embedding:
\begin{equation}
    \mathbf{h}_t =
    W_m \mathbf{m}_t^\sigma
    + \mathbf{e}_\sigma(\sigma),
\end{equation}
where $\mathbf{m}_t^\sigma$ denotes a noisy motion frame and $\mathbf{e}_\sigma$ is the noise-level embedding.
To preserve temporal ordering, we adopt Cosmos3's 3D multimodal rotary positional embeddings (mRoPE), assigning consecutive temporal positions to motion frames while keeping the spatial coordinates fixed.

\paragraph{Training.}
We pretrain the Motion Generator on text-to-motion and text-and-image-to-motion generation.
Following the rectified-flow formulation, we sample a noise level $\sigma$ from a shifted logit-normal distribution and construct
\begin{equation}
    \mathbf{M}^\sigma =
    (1-\sigma)\mathbf{M} + \sigma\boldsymbol{\epsilon},
    \quad
    \boldsymbol{\epsilon}\sim\mathcal{N}(0,\mathbf{I}).
\end{equation}
Unlike velocity prediction, our Motion Generator directly predicts the clean motion $\hat{\mathbf{M}}$ ($x_0$-prediction) from $\mathbf{M}^\sigma$, conditioned on the Reasoner's representations and body shape.

We train the Motion Generator with an $x_0$-prediction objective:
\begin{equation}
    \mathcal{L}_{M}
    = \mathcal{L}_{\mathrm{feat}}
    + \mathcal{L}_{\mathrm{aux}},
\end{equation}
where $\mathcal{L}_{\mathrm{feat}}$ is the mean squared error between predicted and ground-truth motion features in the normalized space.
The auxiliary loss $\mathcal{L}_{\mathrm{aux}}$ encourages accurate joint reconstruction, temporal consistency, and physically plausible foot-contact behavior.
We provide the detailed formulation in supplementary Sec.~\ref{sec:supp_motion_loss}.
Throughout pretraining, the Reasoner remains frozen.

\begin{table*}[t]
    \centering
    \small
    \setlength{\tabcolsep}{0pt}
    \setlength{\dashlinedash}{1.5pt}
    \setlength{\dashlinegap}{2.5pt}
    \begin{tabular*}{\textwidth}{@{\extracolsep{\fill}} l c ccccc cccc @{}}
        \toprule
        \multirow{2}{*}{Methods} & \multirow{2}{*}{Input} & \multicolumn{5}{c}{Reconstruction $\downarrow$} & \multicolumn{4}{c}{Quality} \\
        \cmidrule(lr){3-7} \cmidrule(lr){8-11}
        & & PA-MPJPE & GA-MPJPE & MPJPE & Root ADE & LPE & R@3 $\uparrow$ & FID $\downarrow$ & Skate $\downarrow$ & Penetration $\downarrow$ \\
        \midrule
        Real motions & - & 0.00 & 0.00 & 0.00 & 0.00 & 0.00 & 91.70 & 0.000 & 14.08 & 1.05 \\
        \midrule
        \multicolumn{11}{l}{\textit{Camera-based}} \\
        \hdashline
        EgoEgo~\cite{egoego} & Pred. Camera & 12.28 & 16.87 & 37.62 & 34.29 & 39.17 & 28.10 & 0.203 & 22.70 & 4.36 \\
        EgoEgo~\cite{egoego} & GT camera & 9.72 & 11.86 & 17.41 & 13.54 & 21.30 & 55.39 & 0.062 & 17.64 & 1.02 \\
        \hdashline
        EgoAllo~\cite{egoallo} & Pred. Camera & 10.99 & 15.54 & 35.34 & 32.48 & 36.85 & 24.00 & 0.456 & 60.41 & 5.40 \\
        EgoAllo~\cite{egoallo} & GT camera & 7.65 & 9.44 & 12.85 & \second{9.13} & 17.17 & 61.92 & 0.159 & 47.61 & 3.11 \\
        \hdashline
        UniEgo~\cite{uniegomotion} & Pred. Camera & 11.17 & 15.39 & 34.67 & 31.59 & 35.63 & 32.32 & 0.203 & 21.92 & 2.66 \\
        UniEgo~\cite{uniegomotion} & GT camera & 7.50 & 8.94 & \third{12.75} & \third{9.68} & \third{15.72} & 66.92 & 0.041 & 14.14 & 0.94 \\
            UniEgo~\cite{uniegomotion} & GT Camera + Video & 6.34 & \second{7.75} & \best{11.19} & \best{8.52} & \best{14.01} & 79.82 & 0.037 & 14.41 & 0.90 \\
        \midrule
        \multicolumn{11}{l}{\textit{Video-based}} \\
                \hdashline
        UniEgo~\cite{uniegomotion} & Video & 7.67 & 18.36 & 41.39 & 38.22 & 42.96 & 64.55 & 0.060 & \third{12.41} & \best{0.67} \\
        \hdashline
        ReViV~\cite{Reviv} & Video & 11.60 & 16.35 & 17.85 & 16.54 & 18.88 & - & - & 34.57 & 4.71 \\
        \hdashline
        SeeMo (Ours) & Video & \third{5.92} & 7.90 & 15.10 & 13.23 & 17.69 & \third{82.29} & \second{0.020} & \second{12.05} & 0.97 \\
        SeeMo (Ours) & Video + Image & \second{5.79} & \third{7.79} & 14.62 & 12.71 & 17.24 & \second{83.57} & \third{0.021} & \best{11.85} & \third{0.88} \\
        SeeMo (Ours) & Video + text & \best{4.81} & \best{6.90} & \second{12.55} & 11.01 & \second{14.76} & \best{92.74} & \best{0.016} & 12.44 & \second{0.73} \\





        \bottomrule
    \end{tabular*}
\caption{
\textbf{Results on egocentric motion reconstruction.}
Camera-based methods perform well on global trajectory metrics when given GT cameras, but degrade substantially with estimated trajectories.
In contrast, SeeMo achieves the best local pose accuracy (PA-MPJPE) using only egocentric video, while maintaining high motion quality (R@3 and FID).
By preserving the pretrained generators' conditioning capabilities, SeeMo further improves reconstruction with image or text inputs.
\best{Best}, \second{second-best}, and \third{third-best} results are highlighted.
}
\vspace{-5pt}
    \label{tab:main_results}
\end{table*}

\subsection{Bridging Video and Human Motion}
\label{subsec:modality_bridge}

\paragraph{Architecture.}
To connect the pretrained Video and Motion Generators, we introduce Visuomotor Bridges (VMBs) at seven corresponding Transformer layers.
Each bridge performs joint attention over the hidden representations of the two generators, using separate normalization, query, key, value, and output projections for each modality.
The resulting attention features are added back to their respective generators through zero-initialized gated residual connections.
This initialization preserves the original behavior of both generators before bridge training.
Both generators remain frozen, with only the newly introduced VMBs optimized.

\paragraph{Temporally Local Grouped Attention.}
Video and motion tokens operate at different temporal resolutions due to the temporal compression of the video VAE.
To efficiently model their correspondence, we introduce \textbf{Temporally Local Grouped (TLG) Attention}.
Specifically, each video latent corresponds to four consecutive motion frames, except for the initial latent, which corresponds to the first motion frame.
Based on this alignment, we partition video and motion tokens into temporally corresponding groups, where each group contains the spatial tokens of one video latent and its associated motion tokens.
Within each group, we perform bidirectional joint attention, allowing visual and motion representations to mutually exchange information regardless of which modality is being generated.
By restricting attention to temporally aligned tokens, TLG attention reduces irrelevant cross-temporal interactions while preserving local visuomotor correspondence.
Moreover, computing attention independently within each group avoids the quadratic cost of dense attention over the entire sequence, improving computational and memory efficiency.
The body-shape token is excluded from bridge attention.

\paragraph{Training.}
We train VMBs on two complementary conditional generation tasks: video-to-motion (V2M) and motion-to-video (M2V).
For V2M, the video latents remain clean while the motion sequence is corrupted with noise.
For M2V, the motion sequence and initial video frame remain clean, while the subsequent video latents are corrupted.
We sample the two tasks with equal probability and optimize
\begin{equation}
    \mathcal{L}_{\mathrm{VMB}} =
    \mathbb{E}_{\mathrm{V2M}}[\mathcal{L}_{M}]
    + 
    \mathbb{E}_{\mathrm{M2V}}[\mathcal{L}_{V}],
\end{equation}
where $\mathcal{L}_{M}$ is the motion reconstruction objective inherited from pretraining and $\mathcal{L}_{V}$ is the original video flow-matching objective~\citep{nvidia2026cosmos3}.
No camera trajectories or text descriptions are used as conditioning inputs during bridge training.
Nevertheless, the pretrained Reasoner enables additional inference capabilities, including text-guided motion reconstruction, without further training.

\section{Experiments}
\label{sec:experiments}
\subsection{Experimental Setup}

\begin{figure*}[t]
    \centering
    \includegraphics[width=\textwidth]{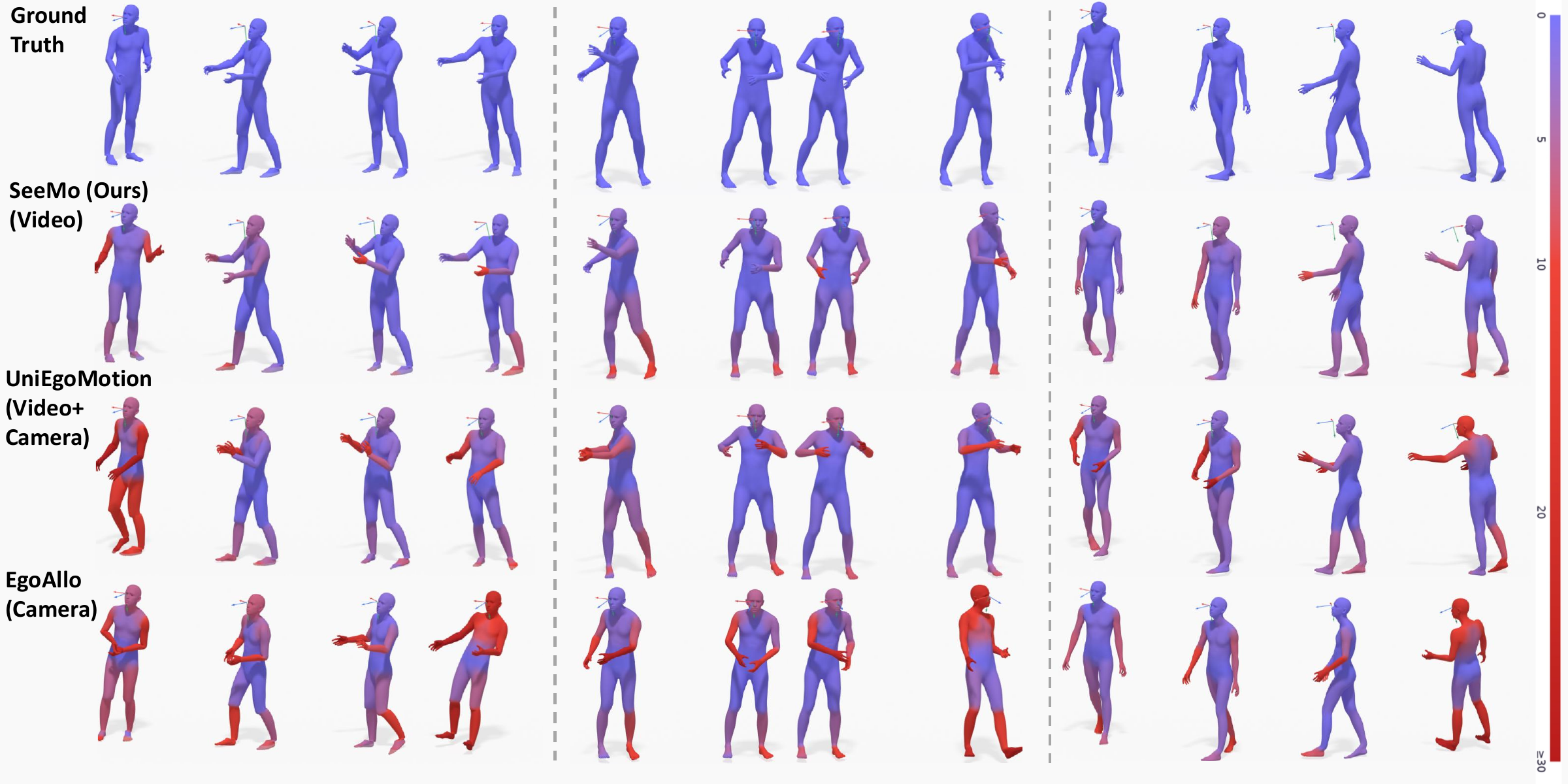}
    \caption{
    \textbf{Comparison of egocentric motion reconstruction.}
    We compare SeeMo, conditioned only on egocentric video, with UniEgoMotion (video and GT camera) and EgoAllo (GT camera only).
    Vertices are colored by their distance from the GT, with red indicating larger errors.
    Despite using no camera trajectories, SeeMo more faithfully reconstructs full-body motion, particularly limb configurations.
    }
    \vspace{-10pt}
    \label{fig:motion_recon_qual}
\end{figure*}

\paragraph{Datasets.}
We use NymeriaPlus~\cite{nymeriaplus} for video adaptation, VMB training, and evaluation of both V2M and M2V.
Unlike EE4D-Motion used by UniEgoMotion~\cite{uniegomotion}, which relies on pseudo ground truth motion obtained by fitting SMPL-X to multiview videos, NymeriaPlus provides mocap based SMPL annotations.
We retarget these annotations to SOMA-30~\cite{soma2026} to unify the motion representation with BONES-SEED, using 112{,}503 training windows (151.6 hours) and 11{,}677 test windows (15.7 hours) from 71 held-out recordings.
We pretrain the Motion Generator on text-motion pairs from BONES-SEED, supplemented with text-image-motion pairs from NymeriaPlus.

\paragraph{Evaluation Protocol and Metrics.}
We use 97-frame clips at 20\,fps with $256 \times 256$ RGB frames.
For ablations, we sample 20 clips per recording (1{,}420 clips).
For V2M, SeeMo takes an egocentric video and body shape as input, optionally conditioned on text or first frame Image.
For M2V, it takes an initial RGB frame and a motion sequence.
For motion reconstruction, we report MPJPE, PA-MPJPE (per-frame alignment) and GA-MPJPE (sequence-level alignment), following ReViV~\cite{Reviv}, and also Root ADE and LPE (Lower body position error).
We additionally evaluate motion quality using FID and R@3 using a shape aware TMR model~\cite{petrovich23tmr}, and also foot skating and floor penetration.
For video generation, we report PSNR, SSIM, LPIPS, DreamSim~\cite{fu2023dreamsim}, and FVD~\cite{unterthiner2019accurategenerativemodelsvideo}.
Further evaluation details are provided in supplementary Sec.~\ref{sec:supp_evaluation}.

\begin{figure*}[t]
    \centering
    \includegraphics[width=\textwidth]{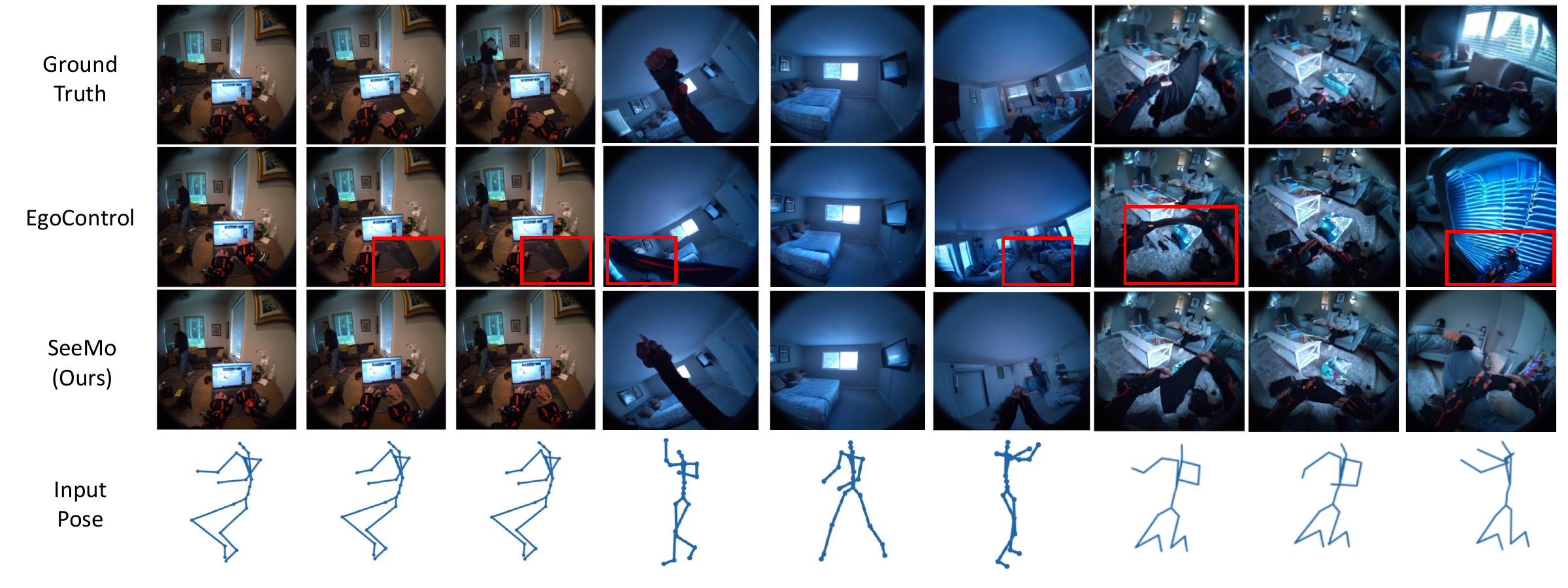}
    \caption{
    \textbf{Comparison of motion-conditioned egocentric video generation.}
    We compare SeeMo with EgoControl using the same initial frame (not shown) and input motion sequence (bottom).
    SeeMo more accurately generates hand movements that follow the input body motion.
    Red boxes highlight inconsistencies between the generated hand movements and input motion in EgoControl.
    }
    \vspace{-5pt}
    \label{fig:video_gen_qual}
\end{figure*}

\paragraph{Baselines.}
For egocentric motion reconstruction, we retrain EgoEgo~\cite{egoego}, EgoAllo~\cite{egoallo},
and UniEgoMotion~\cite{uniegomotion} on NymeriaPlus with the additional shape input just like SeeMo. We evaluate their camera trajectory conditioned versions with
both GT camera trajectories and trajectories estimated from the
input RGB by Depth Anything 3~\citep{depthanything3}.
We run the released ReViV~\cite{Reviv} checkpoint on overlapping RGB
windows and stitch the predictions. Its reconstruction scores use
16 corresponding joints. The other methods use 23 body joints.
ReViV's pretraining includes Nymeria, with unknown overlap with our
test recordings. For M2V, we adapt EgoControl~\cite{egocontrol} to the
same Cosmos3-Edge backbone and compare with a direct Cosmos3-Edge
fine-tune that encodes body motion as action tokens. Both baselines
receive the first RGB frame and the same reference motion sequence. Details are provided in supplementary Sec.~\ref{sec:supp_baselines}.

\subsection{Results}

\paragraph{Egocentric Motion Reconstruction.}
As shown in Tab.~\ref{tab:main_results}, SeeMo outperforms prior video-based methods across all reconstruction metrics while maintaining high motion quality.
Camera-based methods achieve strong global reconstruction accuracy with GT trajectories, but degrade significantly when using estimated cameras.
In contrast, SeeMo achieves the best local pose accuracy using only egocentric video, outperforming even methods given GT camera trajectories (5.92 vs.\ 6.34\,cm PA-MPJPE).
Qualitative results in Fig.~\ref{fig:motion_recon_qual} further highlight SeeMo's more accurate full-body reconstruction, particularly in limb configurations. Additional qualitative results are presented in supplementary Sec.~\ref{sec:supp_qualitative} and in our supplementary video.

\paragraph{Resolving Ambiguity with Multimodal Inputs.}

\begin{figure}[t]
    \centering
    \includegraphics[width=\columnwidth]{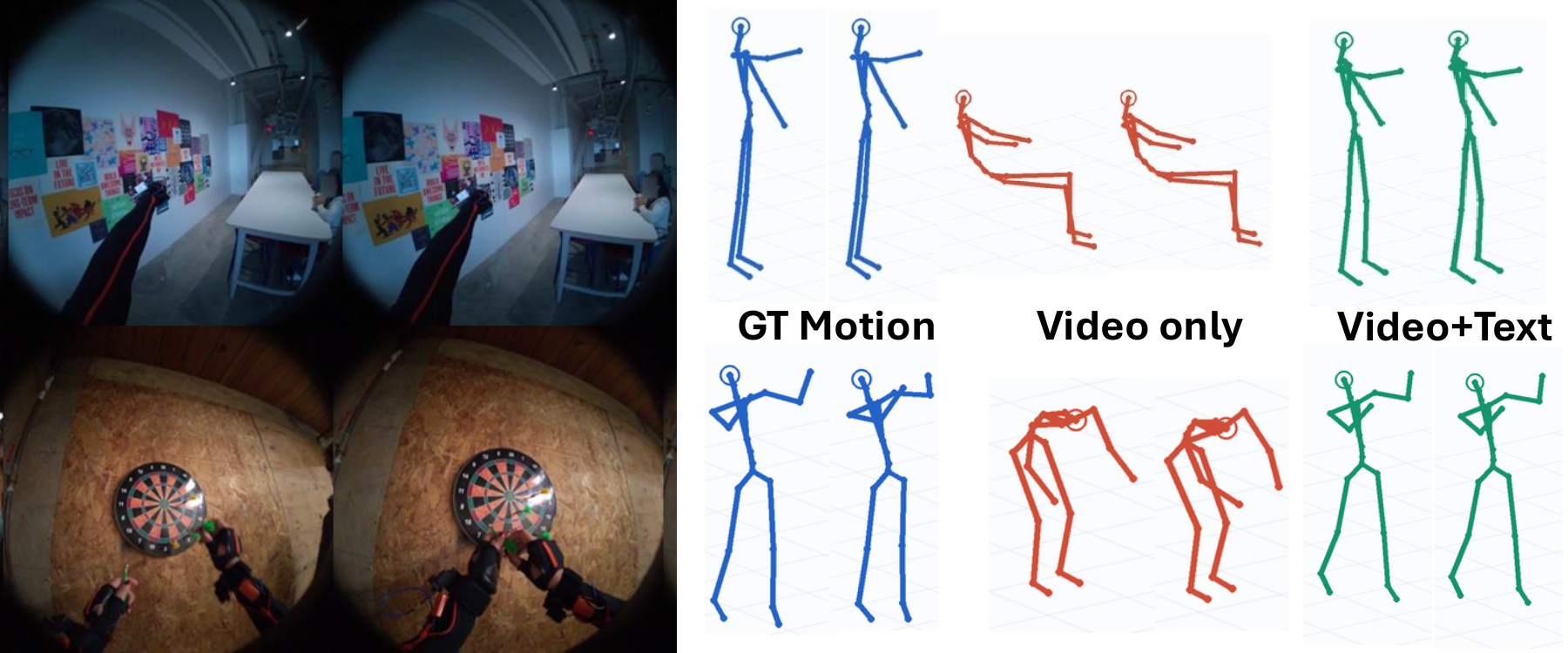}
\caption{
\textbf{Resolving motion ambiguity with multimodal inputs.}
Compared with video-only reconstruction, text-guided SeeMo recovers body poses more consistent with the ground truth.
}
    \label{fig:remove_ambiguity}
\end{figure}

Egocentric video often reveals only the wearer's hands and surroundings, leaving much of the body unobserved.
Consequently, similar visual observations can correspond to different full-body poses, such as sitting or standing.
Text provides complementary cues about the wearer's actions and posture, helping resolve this ambiguity. Because bridge training updates only the VMBs, SeeMo preserves the Motion Generator's text conditioning through the Reasoner, allowing the same checkpoint to combine video and text at inference.
As illustrated in Fig.~\ref{fig:remove_ambiguity}, text provides complementary semantic cues that resolve ambiguities left by video alone.
Consistently, adding text reduces MPJPE from 15.10 to 12.55\,cm, PA-MPJPE from 5.92 to 4.81\,cm, and LPE from 17.69 to 14.76\,cm (Tab.~\ref{tab:main_results}).

\paragraph{Human-Controlled Egocentric Video Generation.}
Given the same initial frame and body-motion sequence, SeeMo achieves
an FVD of 41.00, compared with 57.66 for EgoControl and 78.00 for the
direct Cosmos3 fine-tune (Tab.~\ref{tab:ego_gen}).
SeeMo also achieves the highest PSNR (19.44\,dB) and lowest DreamSim (0.144), indicating
closer agreement with the recorded future frames.
SeeMo and EgoControl both achieve an SSIM of 0.581.
Qualitative results in Fig.~\ref{fig:video_gen_qual} further show that SeeMo generates body movements more consistent with the input body poses than EgoControl.
\begin{table}[t]
    \centering
    \small
    \setlength{\tabcolsep}{0pt}
    \begin{tabular*}{\columnwidth}{@{\extracolsep{\fill}} l ccccc @{}}
        \toprule
        Methods & FVD $\downarrow$ & DreamSim $\downarrow$
& PSNR $\uparrow$ & SSIM $\uparrow$ & LPIPS $\downarrow$ \\
        \midrule
        Cosmos finetune & \third{78.00} & \third{0.172} & \third{18.34} & \third{0.543} & \third{0.299} \\
        EgoControl~\cite{egocontrol} & \second{57.66} & \second{0.151} & \second{19.25} & \best{0.581} & \best{0.245} \\
        SeeMo (Ours) & \best{41.00} & \best{0.144} & \best{19.44} & \best{0.581} & \second{0.252} \\
        \bottomrule
    \end{tabular*}
    \caption{\textbf{Quantitative results on egocentric video generation.} We highlight the \best{best}, \second{second best}, and \third{third best} results.}
    \label{tab:ego_gen}
\end{table}

\subsection{Analysis}

\begin{table*}[t]
    \centering
    \small
    \setlength{\tabcolsep}{0pt}
    \begin{tabular*}{\textwidth}{@{\extracolsep{\fill}} l cccc cccc @{}}
        \toprule
        \multirow{2}{*}{Methods} 
        & \multicolumn{4}{c}{Reconstruction $\downarrow$} 
        & \multicolumn{4}{c}{Video Generation} \\
        \cmidrule(lr){2-5} \cmidrule(lr){6-9}
        & MPJPE & PA-MPJPE & UPE & LPE 
        & SSIM $\uparrow$ & LPIPS $\downarrow$ 
        & DreamSim $\downarrow$ & FVD $\downarrow$ \\
        \midrule

        \hspace{1em}w/o motion pretraining
        & 39.83 & 19.67 & 39.39 & 40.50
        & \third{0.5455} & 0.2934 & 0.1555 & 71.21 \\
        \hspace{1em}w/o shape conditioning
        & \third{18.91} & \third{9.03} & \third{17.50} & \third{21.10}
        & 0.5451 & \third{0.2865} & \third{0.1509} & \third{69.50} \\
        \hspace{1em}w/o V2M
        & 82.31 & 31.16 & 83.95 & 79.75
        & \second{0.5568} & \second{0.2744} & \second{0.1495} & \best{63.88} \\

        \hspace{1em}w/o M2V
        & \second{17.81} & \second{8.91} & \second{16.03} & \second{20.56}
        & 0.2914 & 0.8159 & 0.7514 & 6166.10 \\


        \hspace{1em}w/o temporally grouped attention
        & 23.44 & 11.24 & 21.81 & 25.98
        & 0.5256 & 0.3175 & 0.1637 & 76.12 \\

        \hspace{1em}w/ cross-only attention
        & 24.73 & 11.82 & 23.14 & 27.21
        & 0.5146 & 0.3274 & 0.1662 & 83.09 \\
        
        \hspace{1em}w/ two directional cross attention
        & 24.94 & 11.91 & 23.56 & 27.07
        & 0.5137 & 0.3269 & 0.1666 & 76.83 \\
        \midrule
        SeeMo (Ours, Full)
        & \best{17.52} & \best{8.80} & \best{15.89} & \best{20.06}
        & \best{0.5578} & \best{0.2728} & \best{0.1487} & \second{67.13} \\

        \bottomrule
    \end{tabular*}
\caption{
\textbf{Ablation study of SeeMo.}
We evaluate the effects of motion pretraining, task unification, and attention design on both reconstruction and video generation.
\best{Best}, \second{second-best}, and \third{third-best} results are highlighted.
}
    \label{tab:ablation}
\end{table*}

\paragraph{Effect of Temporally Local Grouped Attention.}
As shown in Tab.~\ref{tab:ablation}, TLG attention improves both motion reconstruction (23.44 to 17.52 MPJPE) and video generation (76.12 to 67.13 FVD).
We attribute this improvement to focusing attention on strongly coupled temporal neighborhoods, while relying on the pretrained generators to model longer range dependencies.
Compared with dense masked attention, TLG achieves $3.59\times$ faster attention computation with up to $77.7\%$ lower peak memory usage.
Further benchmarks are provided in supplementary Sec.~\ref{sec:supp_tlg_benchmarks}.

\paragraph{Effect of Task Unification.}
We train two single-task variants using the same bidirectional VMB architecture, supervising either V2M or M2V alone.
As shown in Tab.~\ref{tab:ablation}, each variant performs poorly on the task it was not trained for.
Training on both tasks not only enables bidirectional generation but also outperforms the corresponding single-task models across all reconstruction metrics (17.52 vs.\ 17.81 MPJPE) and most video generation metrics (SSIM, LPIPS, and DreamSim), with only a slight trade-off in FVD (67.13 vs.\ 63.88).
These results suggest that jointly learning both directions benefits their shared visuomotor representations.

\paragraph{Effect of bidirectional shared attention.}
Both directional tasks, V2M and M2V, use the same bidirectional
attention operation at each VMB. Under the same two training tasks,
computing the two directions as separate cross-attention operations
increases V2M MPJPE from 17.52 to 24.94\,cm and M2V FVD from 67.13
to 76.83 (Tab.~\ref{tab:ablation}). The directional cross-only
variant removes within-modality attention from the bridge. Its performance also drops
to 24.73\,cm MPJPE and 83.09 FVD. These results support our premise
that reciprocal prediction benefits when each stream can weigh cues
from the other modality together with its own context in a shared
attention operation (Sec.~\ref{sec:intro}).

\paragraph{Effect of Human Motion Pretraining.}
Without motion pretraining, MPJPE more than doubles (17.52 to 39.83\,cm), while R@3 drops from 81.08 to 25.64 and motion FID increases from 0.026 to 1.046 (Tabs.~\ref{tab:ablation} and~\ref{tab:motion_pretraining_quality}).
M2V performance also degrades (67.13 to 71.21 FVD).
Removing shape conditioning further increases MPJPE from 17.52 to 18.91\,cm, highlighting the benefit of subject-specific body geometry.
These results highlight the importance of pretrained motion priors, allowing the VMBs to focus on learning interactions rather than motion dynamics from scratch.

\begin{table}[t]
    \centering
    \small
    \setlength{\tabcolsep}{0pt}
    \begin{tabular*}{\columnwidth}{@{\extracolsep{\fill}} lcccc @{}}
        \toprule
        Method & R@3 $\uparrow$ & FID $\downarrow$
               & Skate $\downarrow$ & Penetration $\downarrow$ \\
        \midrule
        w/o motion pretraining & 25.64 & 1.046 & 13.09 & 0.01 \\
        SeeMo (Ours) & \best{81.08} & \best{0.026} & \best{12.01} & 1.03 \\
        \bottomrule
    \end{tabular*}
    \caption{
    \textbf{Effect of pretraining on motion quality.}
    Pretraining substantially improves semantic alignment (R@3) and motion realism (FID).
    The scratch model's near-zero penetration reflects floating feet, with both feet above the floor in 93\% of frames.
    }
    \label{tab:motion_pretraining_quality}
\end{table}

\vspace{-2pt}

\paragraph{Inferred Text Conditioning.}
As shown in Tab.~\ref{tab:inferred_text}, VLM-inferred (Qwen3.8-27B) captions reduce MPJPE from 15.83 to 14.50\,cm, approaching GT-caption performance (13.54\,cm).
This suggests that semantic cues help resolve motion ambiguity beyond reliance on GT caption distributions. We test it on 200k model on a test set subset.

\begin{table}[t]
    \centering
    \small
    \setlength{\tabcolsep}{0pt}
    \begin{tabular*}{\columnwidth}{@{\extracolsep{\fill}} l ccc @{}}
        \toprule
        Conditioning & MPJPE $\downarrow$ & PA-MPJPE $\downarrow$ & GA-MPJPE $\downarrow$ \\
        \midrule
        Video only
        & \third{15.83} & \third{6.02} & \third{8.16} \\
        + Inferred text
        & \second{14.50} & \second{5.70} & \second{7.86} \\
        + GT text
        & \best{13.54} & \best{5.22} & \best{7.40} \\
        \bottomrule
    \end{tabular*}
    \caption{
\textbf{Effect of inferred text conditioning.} Inferred captions are generated from videos by a frozen VLM.}
\vspace{-10pt}
    \label{tab:inferred_text}
\end{table}

\begin{figure*}[t]
    \centering
    \includegraphics[width=\textwidth]{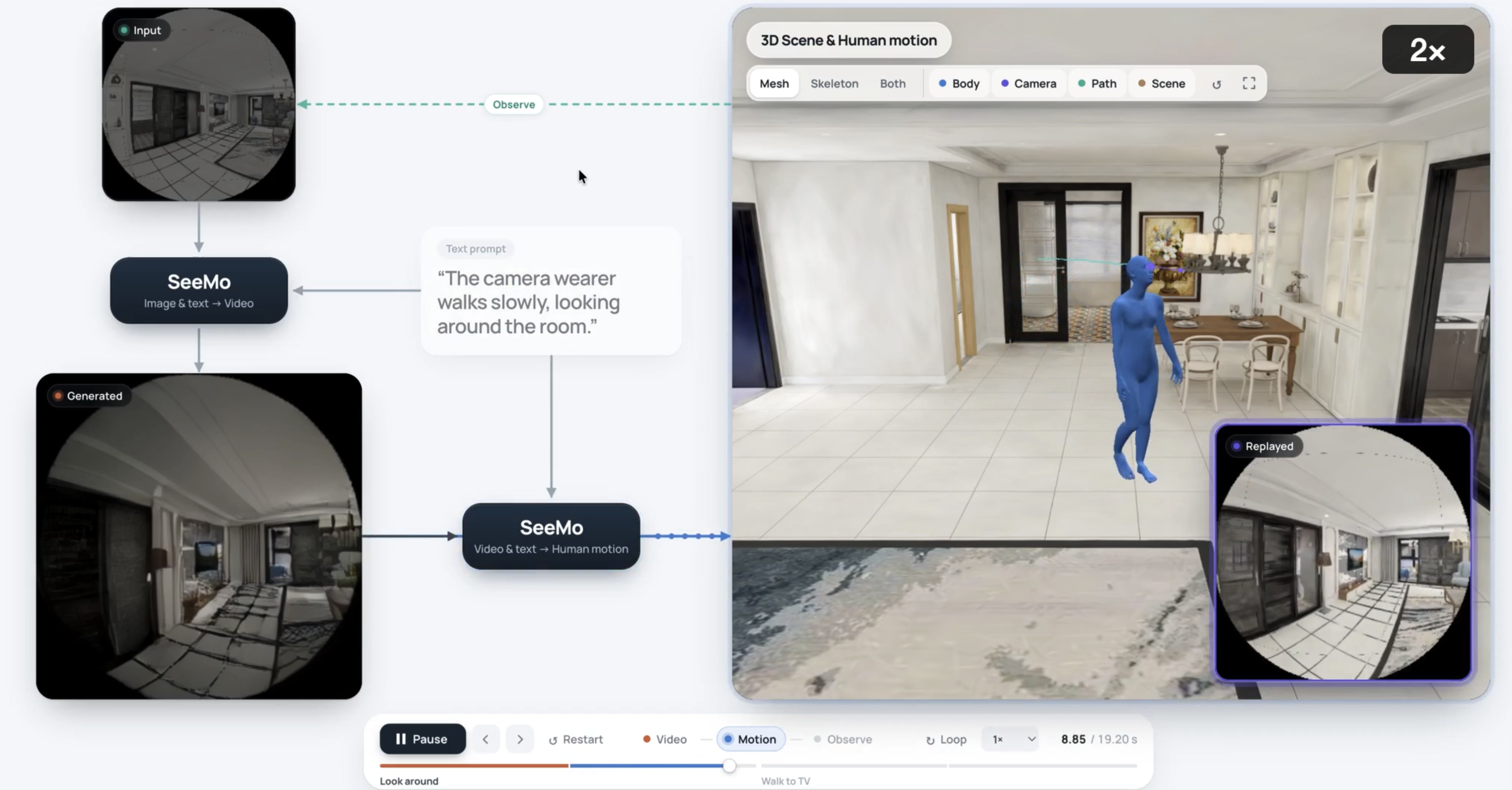}

\caption{
\textbf{Closed-loop video-guided human motion generation.}
SeeMo generates egocentric video from an initial image and text prompt, then infers 3D human motion guided by the generated video and text.
The motion is replayed in a 3D scene to obtain new observations for subsequent generation, enabling closed-loop rollout. See more examples in our \href{https://lgai-research.github.io/SeeMo}{Project Website}.
}

    \label{fig:suppl_video_guided_motion_gen}
\end{figure*}

\subsection{Applications}

\paragraph{Motion Generation via Egocentric Video.}
As illustrated in Fig.~\ref{fig:suppl_video_guided_motion_gen}, SeeMo enables video-guided human motion generation by composing its pretrained generative capabilities.
Given an initial egocentric image and a text prompt, SeeMo first synthesizes a video, then generates 3D human motion guided by both the video and text.
The intermediate video provides evolving visual context for motion generation, including how the viewpoint changes as the action unfolds.
Furthermore, the generated motion can be replayed in a 3D scene to obtain new egocentric observations, enabling closed-loop rollouts.
We encourage readers to explore these results in our supplementary video.
Looking ahead, video-guided human motion generation presents a promising direction, analogous to World Action Models in robotics.


\vspace{-2pt}
\section{Conclusion}
\label{sec:conclusion}
We presented \textbf{SeeMo}, a unified human motion world model that connects egocentric video and 3D human motion.
Through Visuomotor Bridges with temporally local grouped attention, SeeMo enables bidirectional information exchange between frozen video and motion generators.
Experiments demonstrate strong performance in both reconstruction and generation, improved efficiency, and flexible multimodal inference without additional training.
Our findings suggest that learning how pretrained generative models communicate is a promising direction for modeling the reciprocal relationship between perception and action.

{
    \small
    \bibliographystyle{ieeenat_fullname}
    \bibliography{main}

@String(CVPR= {IEEE Conf. Comput. Vis. Pattern Recog.})

@String(ICCV= {Int. Conf. Comput. Vis.})

@String(ECCV= {Eur. Conf. Comput. Vis.})

@String(TOG= {ACM Trans. Graph.})

@String(CVPR  = {CVPR})

@String(ICCV  = {ICCV})

@String(ECCV  = {ECCV})

@String(TOG   = {ACM TOG})

@InProceedings{Reviv,
author="Lyu, Xiaozhong
and Li, Gen
and Qian, Zhiyin
and Zhang, Xucong
and Pollefeys, Marc
and Tang, Siyu",
editor="Favaro, Paolo
and Kukelova, Zuzana
and Maki, Atsuto
and Rohrbach, Anna
and Schindler, Konrad
and Tombari, Federico",
title="ReViV: Reconstructing the Viewer and the View in 4D from Monocular Egocentric Video",
booktitle="Computer Vision -- ECCV 2026",
year="2026",
publisher="Springer Nature Switzerland",
address="Cham",
pages="428--446",
isbn="978-3-032-37281-9"
}

@misc{wang2025ego4o,
      title={Ego4o: Egocentric Human Motion Capture and Understanding from Multi-Modal Input}, 
      author={Jian Wang and Rishabh Dabral and Diogo Luvizon and Zhe Cao and Lingjie Liu and Thabo Beeler and Christian Theobalt},
      year={2025},
      eprint={2504.08449},
      archivePrefix={arXiv},
      primaryClass={cs.CV},
      url={https://arxiv.org/abs/2504.08449}, 
}

@inproceedings{kim2026dwm,
  title={Dexterous World Models},
  author={Kim, Byungjun and Kim, Taeksoo and Lee, Junyoung and Joo, Hanbyul},
  booktitle={Proceedings of the IEEE/CVF Conference on Computer Vision and Pattern Recognition (CVPR)},
  year={2026}
}

@misc{bai2025peva,
        title={Whole-Body Conditioned Egocentric Video Prediction}, 
        author={Yutong Bai and Danny Tran and Amir Bar and Yann LeCun and Trevor Darrell and Jitendra Malik},
        year={2025},
        eprint={2506.21552},
        archivePrefix={arXiv},
        primaryClass={cs.CV},
        url={https://arxiv.org/abs/2506.21552}, 
  }

@inproceedings{xiu2026egotwin,
  title={EgoTwin: Dreaming Body and View in First Person},
  author={Xiu, Jingqiao and Hong, Fangzhou and Li, Yicong and Li, Mengze and Wang, Wentao and Han, Sirui and Pan, Liang and Liu, Ziwei},
  booktitle={International Conference on Learning Representations},
  year={2026}
}

@misc{hwang2026egoforcerobustonlineegocentric,
      title={EgoForce: Robust Online Egocentric Motion Reconstruction via Diffusion Forcing}, 
      author={Inwoo Hwang and Donggeun Lim and Hojun Jang and Young Min Kim},
      year={2026},
      eprint={2605.13041},
      archivePrefix={arXiv},
      primaryClass={cs.CV},
      url={https://arxiv.org/abs/2605.13041}, 
}

@inproceedings{egoego,
  title={Ego-Body Pose Estimation via Ego-Head Pose Estimation},
  author={Li, Jiaman and Liu, Karen and Wu, Jiajun},
  booktitle={Proceedings of the IEEE/CVF Conference on Computer Vision and Pattern Recognition},
  pages={17142--17151},
  year={2023}
}

@inproceedings{uniegomotion,
        title={UniEgoMotion: A Unified Model for Egocentric Motion Reconstruction, Forecasting, and Generation},
        author={Patel, Chaitanya and Nakamura, Hiroki and Kyuragi, Yuta and Kozuka, Kazuki and Niebles, Juan Carlos and Adeli, Ehsan},
        booktitle={Proceedings of the IEEE/CVF International Conference on Computer Vision},
        pages={10318--10329},
        year={2025}
      }

@inproceedings{egoallo,
    title={Estimating body and hand motion in an ego-sensed world},
    author={Yi, Brent and Ye, Vickie and Zheng, Maya and Li, Yunqi and M{\"u}ller, Lea and Pavlakos, Georgios and Ma, Yi and Malik, Jitendra and Kanazawa, Angjoo},
    booktitle={Proceedings of the Computer Vision and Pattern Recognition Conference},
    pages={7072--7084},
    year={2025}
}

@InProceedings{egocontrol,
    author    = {Pallotta, Enrico and Azar, Sina Mokhtarzadeh and Doorenbos, Lars and Ozsoy, Serdar and Iqbal, Umar and Gall, Juergen},
    title     = {EgoControl: Controllable Egocentric Video Generation via 3D Full-Body Poses},
    booktitle = {Proceedings of the IEEE/CVF Conference on Computer Vision and Pattern Recognition (CVPR)},
    month     = {June},
    year      = {2026},
    pages     = {4269-4279}
}

@article{TEC, title={The Theory of Event Coding (TEC):A framework for perceptionand action planning}, volume={24}, DOI={10.1017/S0140525X01000103}, number={5}, journal={Behavioral and Brain Sciences}, author={Hommel, Bernhard and Müsseler, Jochen and Aschersleben, Gisa and Prinz, Wolfgang}, year={2001}, pages={849–878}}

@article{warren1988direction,
author = {Warren, William and Hannon, Daniel},
year = {1988},
month = {11},
pages = {162-163},
title = {Direction of self-motion is perceived from optical flow},
volume = {336},
journal = {Nature},
doi = {10.1038/336162a0}
}

@article{Shadmehr2010ErrorCS,
  title={Error correction, sensory prediction, and adaptation in motor control.},
  author={Reza Shadmehr and Maurice A. Smith and John W. Krakauer},
  journal={Annual review of neuroscience},
  year={2010},
  volume={33},
  pages={
          89-108
        },
  url={https://api.semanticscholar.org/CorpusID:147307}
}

@article{LEINWEBER20171420,
title = {A Sensorimotor Circuit in Mouse Cortex for Visual Flow Predictions},
journal = {Neuron},
volume = {95},
number = {6},
pages = {1420-1432.e5},
year = {2017},
issn = {0896-6273},
doi = {https://doi.org/10.1016/j.neuron.2017.08.036},
url = {https://www.sciencedirect.com/science/article/pii/S0896627317307791},
author = {Marcus Leinweber and Daniel R. Ward and Jan M. Sobczak and Alexander Attinger and Georg B. Keller}
}

@article{KELLER2012809,
title = {Sensorimotor Mismatch Signals in Primary Visual Cortex of the Behaving Mouse},
journal = {Neuron},
volume = {74},
number = {5},
pages = {809-815},
year = {2012},
issn = {0896-6273},
doi = {https://doi.org/10.1016/j.neuron.2012.03.040},
url = {https://www.sciencedirect.com/science/article/pii/S0896627312003844},
author = {Georg B. Keller and Tobias Bonhoeffer and Mark Hübener}
}

@article {Bougou,
	author = {Bougou, V. and Gamez, J. and Rosario, E. R. and Liu, C. and Pejsa, K. and Bari, A. and Andersen, R. A.},
	title = {Hierarchical and Context-Dependent Encoding of Actions in Human Posterior Parietal and Motor Cortex},
	elocation-id = {2025.11.10.687245},
	year = {2025},
	doi = {10.1101/2025.11.10.687245},
	publisher = {Cold Spring Harbor Laboratory},
	URL = {https://www.biorxiv.org/content/early/2025/11/13/2025.11.10.687245},
	eprint = {https://www.biorxiv.org/content/early/2025/11/13/2025.11.10.687245.full.pdf},
	journal = {bioRxiv}
}

@article{nvidia2026cosmos3,
  title = {Cosmos 3: Omnimodal World Models for Physical AI},
  author = {{NVIDIA}},
  journal = {arXiv preprint arXiv:2606.02800},
  year = {2026},
  url = {https://research.nvidia.com/labs/cosmos-lab/cosmos3/technical-report.pdf}
}

@article{soma2026,
  title={SOMA: Unifying Parametric Human Body Models},
  author={Jun Saito and Jiefeng Li and Michael de Ruyter and Miguel Guerrero and Edy Lim and Ehsan Hassani and Roger Blanco Ribera and Hyejin Moon and Magdalena Dadela and Marco Di Lucca and Qiao Wang and Xueting Li and Sam Wu and Chaeyeon Chung and Yeongho Seol and Jan Kautz and Simon Yuen and Umar Iqbal},
  journal={arXiv preprint arXiv:2603.16858},
  eprint={2603.16858},
  archivePrefix={arXiv},
  year={2026},
  url={https://arxiv.org/abs/2603.16858},
}

@article{Kimodo2026,
  title     = {Kimodo: Scaling Controllable Human Motion Generation},
  author    = {Rempe, Davis and others},
  journal   = {arXiv preprint arXiv:2603.15546},
  year      = {2026}
}

@misc{nvidia2025cosmospredict2,
  title={Cosmos-Predict2: World Simulation Model for Physical AI},
  author={NVIDIA},
  url={https://github.com/nvidia-cosmos/cosmos-predict2},
  year={2025}
}

@article{hymotion2025,
  title={HY-Motion 1.0: Scaling Flow Matching Models for Text-To-Motion Generation},
  author={Tencent Hunyuan 3D Digital Human Team},
  journal={arXiv preprint arXiv:2512.23464},
  year={2025}
}

@article{bu2026movenszero,
  title   = {Movens-Zero: Scaling Humanoid Motion Foundation Models with
             Large-Scale Human Videos},
  author  = {Wendong Bu and Tinghong Ye and Qizhou Wang and Jiacheng Li and
             Zhiqi Ge and Yuze Lin and Zhongqi Yue and Yi Su and Jingyu Wang and
             Kai Shen and Jingdong Liu and Chengyuan Deng and Xiaoxuan Chen and
             Xin Tan and Jiaming Ji and Wenqiao Zhang and Chenghong Jiang and
             Tuoyu Li and Siliang Tang and Jun Xiao and Tat-Seng Chua and
             Yueting Zhuang and Xingxing Wang and Juncheng Li},
  journal = {Technical Report},
  year    = {2026}
}

@misc{fan2025zerozeroshotmotiongeneration,
      title={Go to Zero: Towards Zero-shot Motion Generation with Million-scale Data}, 
      author={Ke Fan and Shunlin Lu and Minyue Dai and Runyi Yu and Lixing Xiao and Zhiyang Dou and Junting Dong and Lizhuang Ma and Jingbo Wang},
      year={2025},
      eprint={2507.07095},
      archivePrefix={arXiv},
      primaryClass={cs.CV},
      url={https://arxiv.org/abs/2507.07095}, 
}

@article{Hommel2019TheoryOE,
  title={Theory of Event Coding (TEC) V2.0: Representing and controlling perception and action},
  author={Bernhard Hommel},
  journal={Attention, Perception \& Psychophysics},
  year={2019},
  volume={81},
  pages={2139 - 2154},
  url={https://api.semanticscholar.org/CorpusID:174810624}
}

@article{ha2018world,
  title={World models},
  author={Ha, David and Schmidhuber, J{\"u}rgen},
  journal={arXiv preprint arXiv:1803.10122},
  volume={2},
  number={3},
  pages={440},
  year={2018}
}

@article{hafner2019dream,
  title={Dream to control: Learning behaviors by latent imagination},
  author={Hafner, Danijar and Lillicrap, Timothy and Ba, Jimmy and Norouzi, Mohammad},
  journal={arXiv preprint arXiv:1912.01603},
  year={2019}
}

@article{maes2026leworldmodel,
  title={Leworldmodel: Stable end-to-end joint-embedding predictive architecture from pixels},
  author={Maes, Lucas and Lidec, Quentin Le and Scieur, Damien and LeCun, Yann and Balestriero, Randall},
  journal={arXiv preprint arXiv:2603.19312},
  year={2026}
}

@article{vjepa_2,
  title={V-jepa 2: Self-supervised video models enable understanding, prediction and planning},
  author={Assran, Mido and Bardes, Adrien and Fan, David and Garrido, Quentin and Howes, Russell and Muckley, Matthew and Rizvi, Ammar and Roberts, Claire and Sinha, Koustuv and Zholus, Artem and others},
  journal={arXiv preprint arXiv:2506.09985},
  year={2025}
}

@misc{ye2026worldactionmodelszeroshot,
      title={World Action Models are Zero-shot Policies},
      author={Seonghyeon Ye and Yunhao Ge and Kaiyuan Zheng and Shenyuan Gao and Sihyun Yu and George Kurian and Suneel Indupuru and You Liang Tan and Chuning Zhu and Jiannan Xiang and Ayaan Malik and Kyungmin Lee and William Liang and Nadun Ranawaka and Jiasheng Gu and Yinzhen Xu and Guanzhi Wang and Fengyuan Hu and Avnish Narayan and Johan Bjorck and Jing Wang and Gwanghyun Kim and Dantong Niu and Ruijie Zheng and Yuqi Xie and Jimmy Wu and Qi Wang and Ryan Julian and Danfei Xu and Yilun Du and Yevgen Chebotar and Scott Reed and Jan Kautz and Yuke Zhu and Linxi "Jim" Fan and Joel Jang},
      year={2026},
      eprint={2602.15922},
      archivePrefix={arXiv},
      primaryClass={cs.RO},
      url={https://arxiv.org/abs/2602.15922},
}

@techreport{nvidia2026gr00t2,
  title       = {{GR00T 2}: Scaling Robot Foundation Models for
                 Generalization, Dexterity, and Adaptation},
  author      = {{NVIDIA et al.}},
  institution = {NVIDIA},
  type        = {Whitepaper},
  year        = {2026},
  url         = {https://research.nvidia.com/labs/gear/gr00t-2/assets/gr00t2_whitepaper.pdf}
}

@article{he2024cameractrl,
      title={CameraCtrl: Enabling Camera Control for Text-to-Video Generation}, 
      author={Hao He and Yinghao Xu and Yuwei Guo and Gordon Wetzstein and Bo Dai and Hongsheng Li and Ceyuan Yang},
      journal={arXiv preprint arXiv:2404.02101},
      year={2024}
}

@inproceedings{wang2024motionctrl,
  title={MotionCtrl: A Unified and Flexible Motion Controller for Video Generation},
  author={Wang, Zhouxia and Yuan, Ziyang and Wang, Xintao and Li, Yaowei and Chen, Tianshui and Xia, Menghan and Luo, Ping and Shan, Ying},
  booktitle={ACM SIGGRAPH 2024 Conference Papers},
  year={2024}
}

@article{xu2024camco,
  title={CamCo: Camera-Controllable 3D-Consistent Image-to-Video Generation},
  author={Xu, Dejia and Nie, Weili and Liu, Chao and Liu, Sifei and Kautz, Jan and Wang, Zhangyang and Vahdat, Arash},
  journal={arXiv preprint arXiv:2406.02509},
  year={2024}
}

@misc{li2026wholebodywamgeneralizingpretrainedworldaction,
      title={WholeBodyWAM: Generalizing Pre-trained World-Action Priors to Humanoid Loco-Manipulation via WBC-Grounded Coordination}, 
      author={Zhuo Li and Yiming Yao and Jim Tan and Mengjie Jing and Zhipeng Dong and Fei Chen},
      year={2026},
      eprint={2609.16644},
      archivePrefix={arXiv},
      primaryClass={cs.RO},
      url={https://arxiv.org/abs/2609.16644}, 
}

@article{tu2026playerone,
  title={Playerone: Egocentric world simulator},
  author={Tu, Yuanpeng and Luo, Hao and Chen, Xi and Bai, Xiang and Wang, Fan and Zhao, Hengshuang},
  journal={Advances in Neural Information Processing Systems},
  volume={38},
  pages={145235--145261},
  year={2026}
}

@article{mereu2025generative,
  title={Generative world modelling for humanoids: 1x world model challenge technical report},
  author={Mereu, Riccardo and Scannell, Aidan and Hou, Yuxin and Zhao, Yi and Jitta, Aditya and Dominguez, Antonio and Acerbi, Luigi and Storkey, Amos and Chang, Paul},
  journal={arXiv preprint arXiv:2510.07092},
  year={2025}
}

@misc{nam2026causaljepalearningworldmodels,
      title={Causal-JEPA: Learning World Models through Object-Level Latent Masking}, 
      author={Heejeong Nam and Quentin Le Lidec and Lucas Maes and Yann LeCun and Randall Balestriero},
      year={2026},
      eprint={2602.11389},
      archivePrefix={arXiv},
      primaryClass={cs.AI},
      url={https://arxiv.org/abs/2602.11389}, 
}

@article{gao2026dreamdojo,
  title={Dreamdojo: A generalist robot world model from large-scale human videos},
  author={Gao, Shenyuan and Liang, William and Zheng, Kaiyuan and Malik, Ayaan and Ye, Seonghyeon and Yu, Sihyun and Tseng, Wei-Cheng and Dong, Yuzhu and Mo, Kaichun and Lin, Chen-Hsuan and others},
  journal={arXiv preprint arXiv:2602.06949},
  year={2026}
}

@INPROCEEDINGS{discord,
  author={Cho, Jungbin and Kim, Junwan and Kim, Jisoo and Kim, Minseo and Kang, Mingu and Hong, Sungeun and Oh, Tae-Hyun and Yu, Youngjae},
  booktitle={2025 IEEE/CVF International Conference on Computer Vision (ICCV)}, 
  title={DisCoRD: Discrete Tokens to Continuous Motion via Rectified Flow Decoding}, 
  year={2025},
  volume={},
  number={},
  pages={14602-14612},
  doi={10.1109/ICCV51701.2025.01355}}

@article{tevet2022human,
  title={Human motion diffusion model},
  author={Tevet, Guy and Raab, Sigal and Gordon, Brian and Shafir, Yonatan and Cohen-Or, Daniel and Bermano, Amit H},
  journal={arXiv preprint arXiv:2209.14916},
  year={2022}
}

@inproceedings{guo2024momask,
  title={Momask: Generative masked modeling of 3d human motions},
  author={Guo, Chuan and Mu, Yuxuan and Javed, Muhammad Gohar and Wang, Sen and Cheng, Li},
  booktitle={2024 IEEE/CVF Conference on Computer Vision and Pattern Recognition (CVPR)},
  pages={1900--1910},
  year={2024},
  organization={IEEE}
}

@inproceedings{pinyoanuntapong2024mmm,
  title={Mmm: Generative masked motion model},
  author={Pinyoanuntapong, Ekkasit and Wang, Pu and Lee, Minwoo and Chen, Chen},
  booktitle={2024 IEEE/CVF Conference on Computer Vision and Pattern Recognition (CVPR)},
  pages={1546--1555},
  year={2024},
  organization={IEEE}
}

@inproceedings{guo2022generating,
  title={Generating diverse and natural 3d human motions from text},
  author={Guo, Chuan and Zou, Shihao and Zuo, Xinxin and Wang, Sen and Ji, Wei and Li, Xingyu and Cheng, Li},
  booktitle={2022 IEEE/CVF Conference on Computer Vision and Pattern Recognition (CVPR)},
  pages={5142--5151},
  year={2022},
  organization={IEEE}
}

@inproceedings{fan2025go,
  title={Go to zero: Towards zero-shot motion generation with million-scale data},
  author={Fan, Ke and Lu, Shunlin and Dai, Minyue and Yu, Runyi and Xiao, Lixing and Dou, Zhiyang and Dong, Junting and Ma, Lizhuang and Wang, Jingbo},
  booktitle={2025 IEEE/CVF International Conference on Computer Vision (ICCV)},
  pages={13336--13348},
  year={2025},
  organization={IEEE}
}

@misc{nymeriaplus,
      title={NymeriaPlus: Enriching Nymeria Dataset with Additional Annotations and Data}, 
      author={Daniel DeTone and Federica Bogo and Eric-Tuan Le and Duncan Frost and Julian Straub and Yawar Siddiqui and Yuting Ye and Jakob Engel and Richard Newcombe and Lingni Ma},
      year={2026},
      eprint={2603.18496},
      archivePrefix={arXiv},
      primaryClass={cs.CV},
      url={https://arxiv.org/abs/2603.18496}, 
}

@misc{egoexo4d,
      title={Ego-Exo4D: Understanding Skilled Human Activity from First- and Third-Person Perspectives}, 
      author={Kristen Grauman and Andrew Westbury and Lorenzo Torresani and Kris Kitani and Jitendra Malik and Triantafyllos Afouras and Kumar Ashutosh and Vijay Baiyya and Siddhant Bansal and Bikram Boote and Eugene Byrne and Zach Chavis and Joya Chen and Feng Cheng and Fu-Jen Chu and Sean Crane and Avijit Dasgupta and Jing Dong and Maria Escobar and Cristhian Forigua and Abrham Gebreselasie and Sanjay Haresh and Jing Huang and Md Mohaiminul Islam and Suyog Jain and Rawal Khirodkar and Devansh Kukreja and Kevin J Liang and Jia-Wei Liu and Sagnik Majumder and Yongsen Mao and Miguel Martin and Effrosyni Mavroudi and Tushar Nagarajan and Francesco Ragusa and Santhosh Kumar Ramakrishnan and Luigi Seminara and Arjun Somayazulu and Yale Song and Shan Su and Zihui Xue and Edward Zhang and Jinxu Zhang and Angela Castillo and Changan Chen and Xinzhu Fu and Ryosuke Furuta and Cristina Gonzalez and Prince Gupta and Jiabo Hu and Yifei Huang and Yiming Huang and Weslie Khoo and Anush Kumar and Robert Kuo and Sach Lakhavani and Miao Liu and Mi Luo and Zhengyi Luo and Brighid Meredith and Austin Miller and Oluwatumininu Oguntola and Xiaqing Pan and Penny Peng and Shraman Pramanick and Merey Ramazanova and Fiona Ryan and Wei Shan and Kiran Somasundaram and Chenan Song and Audrey Southerland and Masatoshi Tateno and Huiyu Wang and Yuchen Wang and Takuma Yagi and Mingfei Yan and Xitong Yang and Zecheng Yu and Shengxin Cindy Zha and Chen Zhao and Ziwei Zhao and Zhifan Zhu and Jeff Zhuo and Pablo Arbelaez and Gedas Bertasius and David Crandall and Dima Damen and Jakob Engel and Giovanni Maria Farinella and Antonino Furnari and Bernard Ghanem and Judy Hoffman and C. V. Jawahar and Richard Newcombe and Hyun Soo Park and James M. Rehg and Yoichi Sato and Manolis Savva and Jianbo Shi and Mike Zheng Shou and Michael Wray},
      year={2024},
      eprint={2311.18259},
      archivePrefix={arXiv},
      primaryClass={cs.CV},
      url={https://arxiv.org/abs/2311.18259}, 
}

@misc{ma2024nymeriamassivecollectionmultimodal,
      title={Nymeria: A Massive Collection of Multimodal Egocentric Daily Motion in the Wild}, 
      author={Lingni Ma and Yuting Ye and Fangzhou Hong and Vladimir Guzov and Yifeng Jiang and Rowan Postyeni and Luis Pesqueira and Alexander Gamino and Vijay Baiyya and Hyo Jin Kim and Kevin Bailey and David Soriano Fosas and C. Karen Liu and Ziwei Liu and Jakob Engel and Renzo De Nardi and Richard Newcombe},
      year={2024},
      eprint={2406.09905},
      archivePrefix={arXiv},
      primaryClass={cs.CV},
      url={https://arxiv.org/abs/2406.09905}, 
}

@article{zhao2026ardy,
  title   = {ARDY: Autoregressive Diffusion with Hybrid Representation for Interactive Human Motion Generation},
  author  = {Zhao, Kaifeng and Petrovich, Mathis and Zhang, Haotian and Wang, Tingwu and Tang, Siyu and Rempe, Davis},
  journal = {ACM Transactions on Graphics (TOG)},
  year    = {2026},
  volume  = {45},
  number  = {4},
  articleno = {86},
  doi     = {10.1145/3811284}
}

@inproceedings{guzov2025hmd,
  title={Hmd 2: Environment-aware motion generation from single egocentric head-mounted device},
  author={Guzov, Vladimir and Jiang, Yifeng and Hong, Fangzhou and Pons-Moll, Gerard and Newcombe, Richard and Liu, C Karen and Ye, Yuting and Ma, Lingni},
  booktitle={2025 International Conference on 3D Vision (3DV)},
  pages={1394--1405},
  year={2025},
  organization={IEEE}
}

@inproceedings{shin2026egomdm,
  author    = {Shin, Soyong and Pahuja, Anuj and Richard, Alexander and Kitani, Kris and Saragih, Jason and Chen, Yuhua and Xu, Weipeng and Halilaj, Eni and Bagautdinov, Timur},
  title     = {EgoMDM: Diffusion-based Human Motion Synthesis from Sparse Egocentric Sensors},
  booktitle = {International Conference on 3D Vision (3DV)},
  year      = {2026},
}

@inproceedings{flag,
  title={Flag: Flow-based 3d avatar generation from sparse observations},
  author={Aliakbarian, Sadegh and Cameron, Pashmina and Bogo, Federica and Fitzgibbon, Andrew and Cashman, Thomas J},
  booktitle={2022 IEEE/CVF Conference on Computer Vision and Pattern Recognition (CVPR)},
  pages={13243--13252},
  year={2022},
  organization={IEEE}
}

@inproceedings{dai2024hmd,
  title={Hmd-poser: On-device real-time human motion tracking from scalable sparse observations},
  author={Dai, Peng and Zhang, Yang and Liu, Tao and Fan, Zhen and Du, Tianyuan and Su, Zhuo and Zheng, Xiaozheng and Li, Zeming},
  booktitle={2024 IEEE/CVF Conference on Computer Vision and Pattern Recognition (CVPR)},
  pages={874--884},
  year={2024},
  organization={IEEE}
}

@inproceedings{jiang2022avatarposer,
  title={Avatarposer: Articulated full-body pose tracking from sparse motion sensing},
  author={Jiang, Jiaxi and Streli, Paul and Qiu, Huajian and Fender, Andreas and Laich, Larissa and Snape, Patrick and Holz, Christian},
  booktitle={European conference on computer vision},
  pages={443--460},
  year={2022},
  organization={Springer}
}

@inproceedings{jiang2024egoposer,
  title={Egoposer: Robust real-time egocentric pose estimation from sparse and intermittent observations everywhere},
  author={Jiang, Jiaxi and Streli, Paul and Meier, Manuel and Holz, Christian},
  booktitle={European Conference on Computer Vision},
  pages={277--294},
  year={2024},
  organization={Springer}
}

@inproceedings{zheng2023realistic,
  title={Realistic full-body tracking from sparse observations via joint-level modeling},
  author={Zheng, Xiaozheng and Su, Zhuo and Wen, Chao and Xue, Zhou and Jin, Xiaojie},
  booktitle={2023 IEEE/CVF International Conference on Computer Vision (ICCV)},
  pages={14632--14642},
  year={2023},
  organization={IEEE}
}

@inproceedings{tome2019xr,
  title={xr-egopose: Egocentric 3d human pose from an hmd camera},
  author={Tome, Denis and Peluse, Patrick and Agapito, Lourdes and Badino, Hernan},
  booktitle={2019 IEEE/CVF International Conference on Computer Vision (ICCV)},
  pages={7727--7737},
  year={2019},
  organization={IEEE}
}

@article{xu2019mo,
  title={Mo 2 cap 2: Real-time mobile 3d motion capture with a cap-mounted fisheye camera},
  author={Xu, Weipeng and Chatterjee, Avishek and Zollhoefer, Michael and Rhodin, Helge and Fua, Pascal and Seidel, Hans-Peter and Theobalt, Christian},
  journal={IEEE transactions on visualization and computer graphics},
  volume={25},
  number={5},
  pages={2093--2101},
  year={2019},
  publisher={IEEE}
}

@article{deshmukh20263dpsm,
  title={E-3DPSM: A State Machine for Event-Based Egocentric 3D Human Pose Estimation},
  author={Deshmukh, Mayur and Akada, Hiroyasu and Rhodin, Helge and Theobalt, Christian and Golyanik, Vladislav},
  journal={arXiv preprint arXiv:2604.08543},
  year={2026}
}

@article{li2026egoposeformer,
  title={EgoPoseFormer v2: Accurate Egocentric Human Motion Estimation for AR/VR},
  author={Li, Zhenyu and Dwivedi, Sai Kumar and Maric, Filip and Chacon, Carlos and Bertsch, Nadine and Arcadu, Filippo and Hodan, Tomas and Ramamonjisoa, Michael and Wonka, Peter and Zhao, Amy and others},
  journal={arXiv preprint arXiv:2603.04090},
  year={2026}
}

@inproceedings{wang2021estimating,
  title={Estimating egocentric 3d human pose in global space},
  author={Wang, Jian and Liu, Lingjie and Xu, Weipeng and Sarkar, Kripasindhu and Theobalt, Christian},
  booktitle={2021 IEEE/CVF International Conference on Computer Vision (ICCV)},
  pages={11480--11489},
  year={2021},
  organization={IEEE}
}

@article{depthanything3,
  title={Depth Anything 3: Recovering the visual space from any views},
  author={Haotong Lin and Sili Chen and Jun Hao Liew and Donny Y. Chen and Zhenyu Li and Guang Shi and Jiashi Feng and Bingyi Kang},
  journal={arXiv preprint arXiv:2511.10647},
  year={2025}
}

@inproceedings{petrovich23tmr,
    title     = {{TMR}: Text-to-Motion Retrieval Using Contrastive {3D} Human Motion Synthesis},
    author    = {Petrovich, Mathis and Black, Michael J. and Varol, G{\"u}l},
    booktitle = {International Conference on Computer Vision ({ICCV})},
    year      = {2023}
}

@misc{fu2023dreamsim,
      title={DreamSim: Learning New Dimensions of Human Visual Similarity using Synthetic Data}, 
      author={Stephanie Fu and Netanel Tamir and Shobhita Sundaram and Lucy Chai and Richard Zhang and Tali Dekel and Phillip Isola},
      year={2023},
      eprint={2306.09344},
      archivePrefix={arXiv},
      primaryClass={cs.CV}
}

@misc{unterthiner2019accurategenerativemodelsvideo,
      title={Towards Accurate Generative Models of Video: A New Metric \& Challenges}, 
      author={Thomas Unterthiner and Sjoerd van Steenkiste and Karol Kurach and Raphael Marinier and Marcin Michalski and Sylvain Gelly},
      year={2019},
      eprint={1812.01717},
      archivePrefix={arXiv},
      primaryClass={cs.CV},
      url={https://arxiv.org/abs/1812.01717}, 
}

@article{hu2021lora,
  title={LoRA: Low-Rank Adaptation of Large Language Models},
  author={Hu, Edward J and Shen, Yelong and Wallis, Phillip and Allen-Zhu, Zeyuan and Li, Yuanzhi and Wang, Shean and Wang, Lu and Chen, Weizhu},
  journal={arXiv preprint arXiv:2106.09685},
  year={2021}
}

@inproceedings{xia2026habitat,
  title={Habitat-gs: A high-fidelity navigation simulator with dynamic gaussian splatting},
  author={Xia, Ziyuan and Xu, Jingyi and Cui, Chong and Yu, Yuanhong and Zhang, Jiazhao and Yan, Qingsong and Ni, Tao and Chen, Junbo and Zhou, Xiaowei and Bao, Hujun and others},
  booktitle={European Conference on Computer Vision},
  pages={306--323},
  year={2026},
  organization={Springer}
}

@misc{jin2026egogeneralistunifyingegocentricactionvideo,
      title={EgoGeneralist: Unifying Egocentric Action-Video Tasks through Video-Native Modeling}, 
      author={Yanlin Jin and Bowen Yang and Cheng Zhang and Yifan Yang and Zhe Li and Jianfei Cai and Kai Zhu},
      year={2026},
      eprint={2611.08477},
      archivePrefix={arXiv},
      primaryClass={cs.CV},
      url={https://arxiv.org/abs/2611.08477}, 
}

@misc{cho2026sceneadaptsceneawareadaptationhuman,
      title={SceneAdapt: Scene-aware Adaptation of Human Motion Diffusion}, 
      author={Jungbin Cho and Minsu Kim and Jisoo Kim and Ce Zheng and Laszlo A. Jeni and Ming-Hsuan Yang and Youngjae Yu and Seonjoo Kim},
      year={2026},
      eprint={2510.13044},
      archivePrefix={arXiv},
      primaryClass={cs.CV},
      url={https://arxiv.org/abs/2510.13044}, 
}

@inproceedings{shafir2024human,
  title={Human Motion Diffusion as a Generative Prior},
  author={Shafir, Yoni and Tevet, Guy and Kapon, Roy and Bermano, Amit Haim},
  year={2024},
  booktitle={The Twelfth International Conference on Learning Representations}
}

@inproceedings{yi2024tesmo,
  author={Yi, Hongwei and Thies, Justus and Black, Michael J. and Peng, Xue Bin and Rempe, Davis},
  title={Generating Human Interaction Motions in Scenes with Text Control},
  booktitle = {ECCV},
  year={2024}
}

@inproceedings{zhong2024smoodi,
  title={SMooDi: Stylized Motion Diffusion Model},
  author={Zhong, Lei and Xie, Yiming and Jampani, Varun and Sun, Deqing and Jiang, Huaizu},
  booktitle={ECCV},
  year={2024}
}

@inproceedings{xie2024omnicontrol,
  title={OmniControl: Control Any Joint at Any Time for Human Motion Generation},
  author={Yiming Xie and Varun Jampani and Lei Zhong and Deqing Sun and Huaizu Jiang},
  booktitle={The Twelfth International Conference on Learning Representations},
  year={2024},
  url={https://openreview.net/forum?id=gd0lAEtWso}
}
}

\clearpage
\setcounter{page}{1}
\maketitlesupplementary

\noindent\textbf{We strongly encourage readers to watch the supplementary video.}
It presents additional qualitative results in motion, including 3D motion
reconstruction comparisons and skeleton overlays (00:00--01:40),
motion-conditioned egocentric video generation without text captions
(01:40--02:12.1), and zero-shot demonstrations in unseen Habitat-GS
~\cite{xia2026habitat} scenes
(02:12.1--04:11.5). In the final demonstrations, SeeMo generates an
egocentric video from an initial view and a text prompt, then uses that
video and the same prompt to generate full-body 3D motion, which we replay
in the scene.

\section{SeeMo Details}
\label{sec:supp_seemo_details}

\subsection{Motion Objective}
\label{sec:supp_motion_loss}

We provide the detailed formulation of the motion objective used to pretrain the Motion Generator and subsequently train the Visuomotor Bridges.
The objective consists of feature reconstruction and auxiliary geometric and contact-aware losses:
\begin{equation}
    \mathcal{L}_{M}
    = \mathcal{L}_{\mathrm{feat}}
    + \mathcal{L}_{\mathrm{aux}}.
\end{equation}

\paragraph{Feature Reconstruction.}
The Motion Generator directly predicts the clean motion $\hat{\mathbf{M}}$ from a noisy sequence $\mathbf{M}^{\sigma}$.
We supervise the prediction using mean squared error in the normalized motion feature space:
\begin{equation}
    \mathcal{L}_{\mathrm{feat}}
    = \mathrm{MSE}(\hat{\mathbf{M}}, \mathbf{M}).
\end{equation}

\paragraph{Auxiliary Losses.}
We incorporate additional supervision to encourage accurate body poses, temporal consistency, and physically plausible foot contacts:
\begin{equation}
\begin{aligned}
\mathcal{L}_{\mathrm{aux}} ={}&
\lambda_{\mathrm{joint}}\mathcal{L}_{\mathrm{joint}}
+ \lambda_{\mathrm{temp}}\mathcal{L}_{\mathrm{temp}} \\
&+ \lambda_{\mathrm{contact}}\mathcal{L}_{\mathrm{contact}} \\
&+ \lambda_{\mathrm{vel}}\mathcal{L}_{\mathrm{footvel}}
+ \lambda_{\mathrm{height}}\mathcal{L}_{\mathrm{footheight}}.
\end{aligned}
\end{equation}

\textbf{Joint reconstruction.}
Let $\mathcal{D}$ denote the differentiable motion decoder that converts motion features into 3D joint positions.
We obtain predicted and ground-truth joint sequences as
\begin{equation}
    \hat{\mathbf{P}} = \mathcal{D}(\hat{\mathbf{M}}),
    \qquad
    \mathbf{P} = \mathcal{D}(\mathbf{M}),
\end{equation}
where denormalization is applied before decoding.
We supervise joint positions after subtracting the mean joint position within each frame:
\begin{equation}
    \mathcal{L}_{\mathrm{joint}}
    = \mathrm{MSE}(
    \hat{\mathbf{P}}-\bar{\hat{\mathbf{P}}},
    \mathbf{P}-\bar{\mathbf{P}}),
\end{equation}
where $\bar{\mathbf{P}}_t$ denotes the mean joint position at frame $t$.

\textbf{Temporal consistency.}
To preserve motion dynamics, we supervise consecutive-frame joint displacements:
\begin{equation}
    \mathcal{L}_{\mathrm{temp}}
    = \mathrm{MSE}(
    \Delta\hat{\mathbf{P}},
    \Delta\mathbf{P}),
\end{equation}
where $\Delta\mathbf{P}_t =
\mathbf{P}_{t+1}-\mathbf{P}_t$.

\textbf{Foot-contact classification.}
Let $c_{t,f}\in\{0,1\}$ denote the ground-truth contact state of foot joint $f$ at frame $t$, and let $\hat{c}_{t,f}$ denote the predicted contact feature after denormalization.
We apply a class-balanced binary cross-entropy loss:
\begin{equation}
    \mathcal{L}_{\mathrm{contact}}
    = \mathbb{E}_{t,f}
    \left[
    \mathrm{BCE}_{w_f}
    \left(2(\hat{c}_{t,f}-0.5),c_{t,f}\right)
    \right],
\end{equation}
where $w_f$ compensates for class imbalance using the empirical contact frequency of each foot joint.

\textbf{Contact-aware foot velocity.}
To discourage foot sliding, we penalize the horizontal velocity of predicted feet during ground-truth contact:
\begin{equation}
\begin{aligned}
    \mathcal{L}_{\mathrm{footvel}}
    = \mathbb{E}_{(t,f)\in\mathcal{C}_{v}}
    \left[
    \left\|
    \frac{
    \hat{\mathbf{p}}_{t+1,f}^{xz}
    -\hat{\mathbf{p}}_{t,f}^{xz}
    }{\Delta t}
    \right\|_2^2
    \right],
\end{aligned}
\end{equation}
where $\mathcal{C}_{v}$ contains valid consecutive-frame pairs for which $c_{t,f}=1$, and $\Delta t=1/20$ seconds.

\textbf{Foot-height reconstruction.}
We additionally supervise the vertical position features of feet during ground-truth contact:
\begin{equation}
    \mathcal{L}_{\mathrm{footheight}}
    = \mathbb{E}_{(t,f)\in\mathcal{C}}
    \left[
    (\hat{q}_{t,f}^{y}-q_{t,f}^{y})^2
    \right],
\end{equation}
where $\mathcal{C}$ denotes valid ground-truth contact frames and $q_{t,f}^{y}$ is the unnormalized local vertical position feature of foot joint $f$.
Using the local position features avoids backpropagating this term through cumulative trajectory reconstruction.

\paragraph{Loss Weights.}
We use
$\lambda_{\mathrm{joint}}=1$,
$\lambda_{\mathrm{temp}}=5$,
$\lambda_{\mathrm{contact}}=0.05$,
$\lambda_{\mathrm{vel}}=1$, and
$\lambda_{\mathrm{height}}=10$.
All losses are evaluated over valid motion frames, with temporal terms restricted to valid consecutive-frame pairs.
The same motion reconstruction objective is retained during VMB training.

\subsection{SeeMo Implementation Details}
\label{sec:supp_implementation_detail}

\paragraph{Motion Generator pretraining details.}
With the Cosmos3-Edge Reasoner frozen, we train on $75\%$ text-to-motion (T2M, equally split between BONES-SEED and NymeriaPlus) and $25\%$ NymeriaPlus text-and-image-to-motion (TI2M).
We retarget NymeriaPlus SMPL to SOMA-30 and use 283-D UniEgoMotion at 20\,fps.
T2M supports up to 200 frames, and TI2M uses 97 frames and a $256\times256$ image.
Caption dropout is $10\%$, with a second independent $10\%$ draw for BONES-SEED.
The seven motion blocks use hidden width 2,048, 16 heads of width 128, and SwiGLU width 3,072.
Each block pairs motion self-attention with cross-attention to the Reasoner's final hidden states, using RMS-normalized cross-attention keys.
The centered neutral joints form a separate body-shape token.
We use noise-level embeddings and Cosmos3 3D rotary positions with consecutive time indices and fixed spatial coordinates.
For clean-motion prediction (Sec.~\ref{sec:supp_motion_loss}), we draw $z\sim\mathcal{N}(0,1)$ and set $\sigma=3u/(1+2u)$ with $u=1-\mathrm{sigmoid}(z)$.

\paragraph{VMB training details.}
We freeze the video backbone (Sec.~\ref{sec:cosmos3_finetuning_details}) and the final pretrained Motion Generator, and train seven bidirectional bridges at every fourth video layer (4--28).
Each bridge has 16 heads of width 128, modality-specific normalization and Q/K/V/O projections, and zero-initialized residual gates.
The first video latent pairs with one motion frame and each later latent with four, giving 25 groups per clip.
The shape token conditions the motion branch separately.
We sample V2M and M2V equally on caption-free NymeriaPlus clips (97 frames, 20\,fps, $256\times256$).
V2M keeps video latents clean and reuses the motion noising schedule and reconstruction loss.
M2V keeps the initial frame and motion clean (motion timestep zero) and applies Waver noise (shift 3) to the remaining video latents. The video velocity flow-matching loss has weight 1 and uniform time weighting.
Both stages use AdamW (fused for motion pretraining) with peak LR $2\times10^{-4}$, $\beta=(0.9,0.99)$, $\epsilon=10^{-8}$, zero weight decay, and gradient-norm clipping at 1.
The schedule is 1,000 updates of linear warmup followed by cosine decay to zero at 200k.
Global batch size is 32 for VMB training.
Pretraining uses BF16 compute with FP32 motion projections. VMB training uses grouped BF16 attention and FP32 bridge parameters and optimizer states.
We use bridge EMA with decay 0.999 from step zero and evaluate the final EMA weights.

\subsection{Cosmos3-Edge Fine-Tuning Details}
\label{sec:cosmos3_finetuning_details}

\paragraph{Video backbone details.}
We adapt Cosmos3-Edge~\cite{nvidia2026cosmos3} on 97-frame NymeriaPlus clips ($256\times256$, 20\,fps).
With empty captions, we sample forward dynamics (first frame and relative camera trajectory to video) and inverse dynamics (video to relative camera trajectory) at a $40{:}25$ ratio.
The native velocity flow-matching loss uses weight 10 per modality, Waver sampling with shift 3, a shared video/action noise schedule, and uniform time weighting.
We apply rank-16 LoRA ($\alpha=32$)~\cite{hu2021lora} to the generator's query, key, value, and output projections.
We also train the video and camera-action input/output projections and the action modality embedding, keeping all other weights frozen.
Training uses BF16 and FusedAdam in AdamW mode (FP32 master weights, $\beta=(0.9,0.99)$, $\epsilon=10^{-8}$, weight decay 0.05, and gradient-norm clipping at 1).
The global batch is 32 (16 clips per GPU, no accumulation).
A base LR of $5\times10^{-5}$, initial schedule factor 0.4, and fourfold camera-action multiplier give initial LRs of $2\times10^{-5}$ for LoRA/video projections and $8\times10^{-5}$ for camera-action modules.
The rates stay fixed for 500 updates, then decay linearly to zero at 200k.
Phase 3 uses the frozen 200k checkpoint from FP32 PowerEMA (rate 0.1).

\section{Evaluation Details}
\label{sec:supp_evaluation}

\paragraph{Motion Reconstruction Metrics.}
We denormalize motion with the generator's training statistics and decode 97 frames of 3D motion on 23 SOMA-30 body joints.
MPJPE averages Euclidean joint errors in the decoded coordinates.
PA-MPJPE aligns each frame separately, and GA-MPJPE aligns the entire sequence once. Both allow rotation, translation, and uniform scaling, with reflections excluded.
Root ADE averages pelvis errors over frames. UPE and LPE average errors over 14 upper-body and nine lower-body joints, respectively, with the pelvis included in LPE.
These raw errors use decoded coordinates and are averaged over evaluation windows in centimeters.
For ReViV's joint mapping and rigid-alignment exceptions, see Sec.~\ref{sec:supp_reviv}.

\paragraph{Motion Quality Metrics.}
A shape-aware TMR encoder adapted on the NymeriaPlus training split embeds both predictions and references using the evaluator's normalization. A fixed template calibrated on training recordings restores omitted joints for 23-joint inputs.
We compute motion FID globally. R@3 is the fraction of captions whose paired motion ranks in the top three by Euclidean distance among 32 candidates, averaged over seeds 0, 1, and 2.
Only retrieval drops incomplete groups, leaving 11{,}648 examples per seed on the deduplicated full test set and 1{,}408 on Random-20. See Sec.~\ref{sec:supp_da3} for baseline cohort counts.
For video-only reconstruction, ground-truth captions are used solely for retrieval scoring.
We measure height-aware foot skating at the ankles and toes with Kimodo at 20\,fps and floor penetration as the mean depth of the lowest foot joint below the calibrated ground plane, both from decoded trajectories.

\paragraph{Video Generation Metrics.}
Given the initial ground-truth image and complete reference motion, we decode generated video with the pretrained VAE and score the 96 predicted frames.
We average framewise PSNR, SSIM, LPIPS (AlexNet v0.1), and DreamSim (pretrained ensemble) across predicted frames and clips.
For FVD, we extract 400-D I3D descriptors from six non-overlapping 16-frame segments per clip and compute the Fr\'echet distance globally across generated and reference descriptors.
\begin{figure*}[t]
    \centering
    \includegraphics[width=\textwidth]{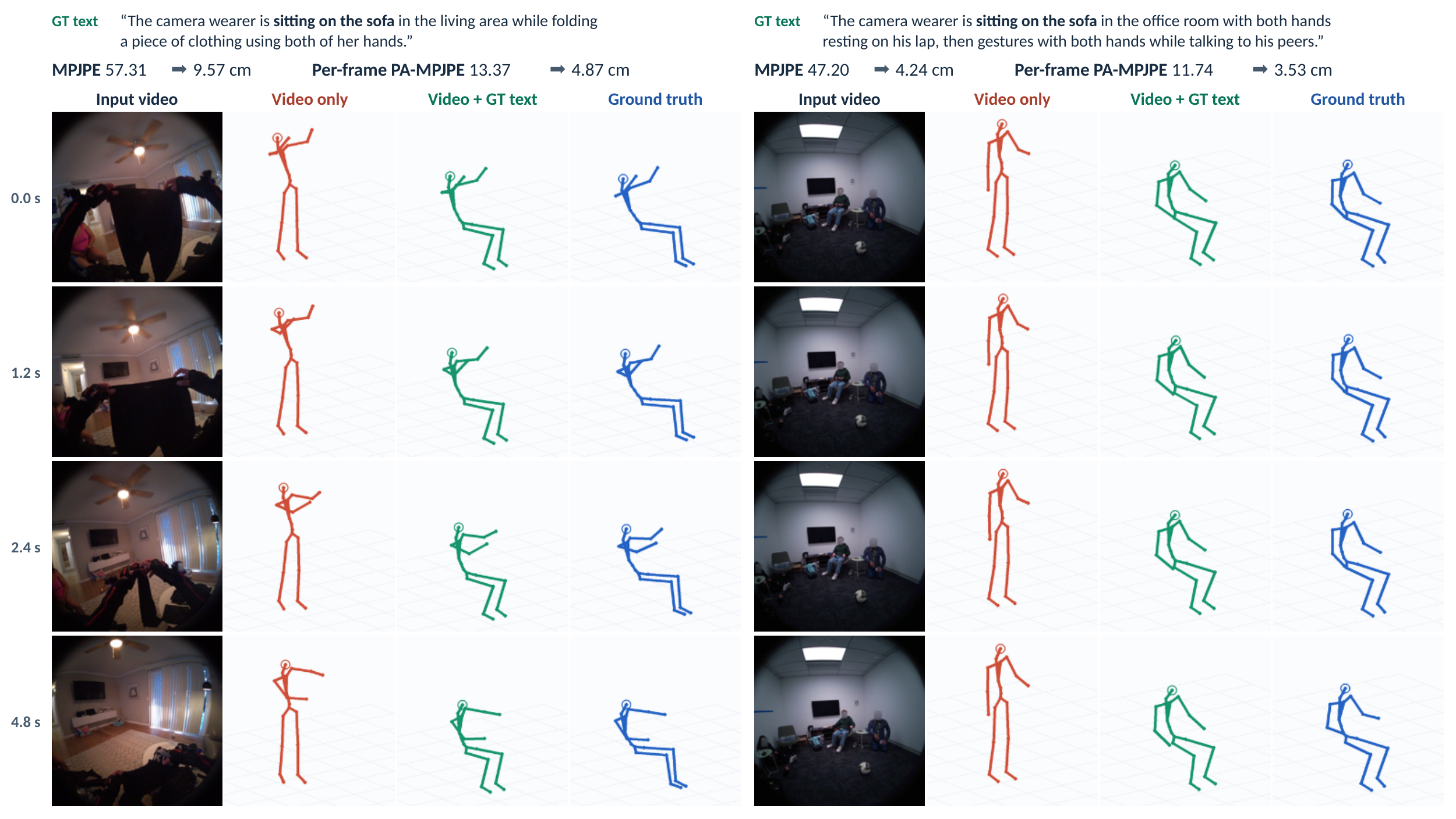}
    \caption{
    \textbf{Additional examples of resolving video-to-motion ambiguity with text.}
    For each example, we show the input video, reconstruction from video alone, reconstruction with the ground-truth caption, and ground-truth motion at 0.0, 1.2, 2.4, and 4.8\,s.
    SeeMo predicts a standing posture from video alone in both examples.
    Adding the caption, which specifies that the wearer is sitting on a sofa, yields a seated reconstruction closer to the ground-truth motion.
    }
    \label{fig:suppl_resolve_ambiguity}
\end{figure*}
\section{Baseline Details}
\label{sec:supp_baselines}
\subsection{Shared Reconstruction Setup}
\label{sec:supp_baseline_data}
We train EgoEgo~\cite{egoego}, EgoAllo~\cite{egoallo}, and UniEgoMotion~\cite{uniegomotion} from scratch on retargeted NymeriaPlus~\cite{nymeriaplus}, with neutral body shape supplied.
EgoEgo and UniEgoMotion receive the centered SOMA-30 skeleton, and EgoAllo receives a 16-D shape code.
The 578/64/71 recording split gives 101{,}576/10{,}927/11{,}911 training/validation/test annotation windows of 97 frames at 20\,fps.
Reconstruction baselines retain repeated annotations.
Full video evaluation uses the 11{,}677 distinct physical windows.
We compare measured floor-calibrated headset trajectories with estimated trajectories (Sec.~\ref{sec:supp_da3}).

\subsection{UniEgoMotion}
\label{sec:supp_uem}
The model predicts 220-D head-aligned Body23 motion using an 18-D camera encoding for tilt, height, and relative yaw and horizontal displacement.
RGB conditioning uses frozen DINOv2 ViT-L/14 features at 5\,fps, held causally on the 20\,fps grid.
One shape-conditioned checkpoint trains with RGB, camera, or both, sampled uniformly.
We use clean-motion MSE with 1{,}000-step cosine diffusion, AdamW ($3\times10^{-5}$, weight decay 0.01), and global batch 64.
We train for 350 epochs (555{,}800 updates), dividing the learning rate by ten at epoch 300, and sample the final stored weights with 1{,}000 ancestral steps.

\subsection{EgoEgo}
\label{sec:supp_egoego}
We place the 9-D camera pose in the native observation stream's head slots after removing initial horizontal translation and yaw and preserving floor height.
The shape-conditioned transformer predicts 207-D clean Body23 motion.
It uses 1{,}000-step cosine diffusion and shares UniEgoMotion's AdamW learning rate, weight decay, batch size, and epoch schedule.
We evaluate the final EMA weights (decay 0.999) with 1{,}000 ancestral steps and use the training-set camera-to-head calibration to place predictions in the common evaluation frame.

\subsection{EgoAllo}
\label{sec:supp_egoallo}
EgoAllo Fourier-encodes its 22-D camera condition and predicts a 202-D state of local joint rotations and foot contacts.
A train-only PCA fit supplies the 16-D shape code for conditioning and rest offsets for forward kinematics.
A fixed camera-to-head transform estimated on training recordings places the reconstructed body.
We train for 200{,}000 updates with native 1{,}000-step cosine diffusion, AdamW (learning rate and weight decay $10^{-4}$), global batch 256, and 1{,}000 warmup updates.
Inference uses native 30-step DDIM.

\begin{figure*}[t]
    \centering
    \includegraphics[width=\textwidth]{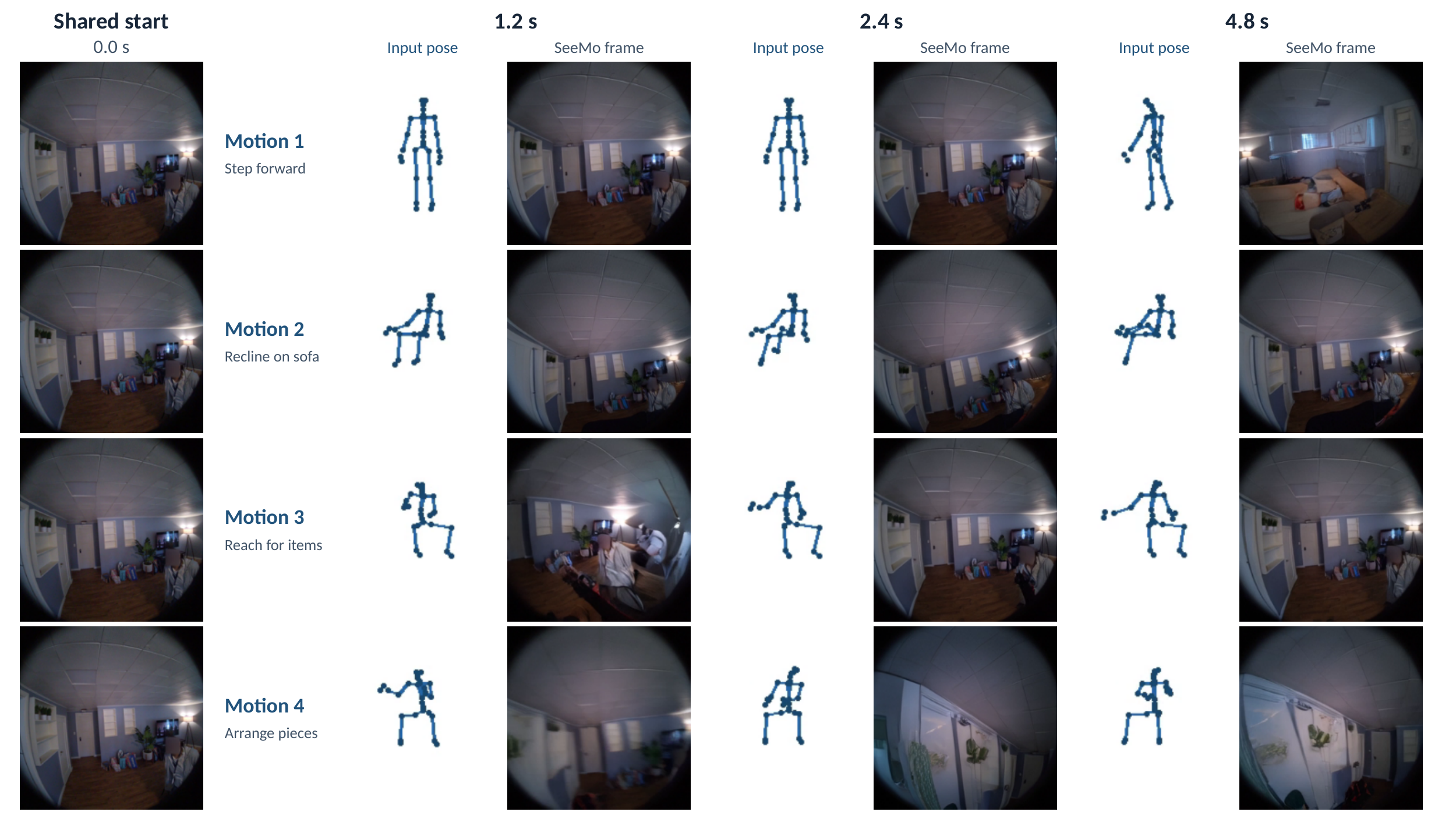}
\caption{
\textbf{Different motion inputs from the same egocentric image.}
SeeMo generates four videos from the same initial RGB frame, body shape, and video noise, varying only the input motion sequence.
Each row pairs the conditioning pose with the generated frame at 1.2, 2.4, and 4.8\,s.
The resulting views evolve differently as the wearer steps forward, reclines, reaches, or arranges puzzle pieces.
}
    \label{fig:supp_same_image_diff_motion}
\end{figure*}

\subsection{Estimated Camera Trajectories}
\label{sec:supp_da3}
We run Depth Anything 3~\cite{depthanything3} (\texttt{DA3NESTED-GIANT-LARGE-1.1}) per clip with official 504-pixel preprocessing. Each camera-conditioned model reuses its measured-camera inference settings.

\subsection{ReViV}
\label{sec:supp_reviv}
The released \texttt{reviv\_500b} checkpoint~\cite{Reviv} takes only RGB.
We run native three-iteration ROAR on three chunks starting at frames 0, 30, and 57, resample each output to 40 frames at 20\,fps, and stitch with prediction-only yaw/translation fits and overlap blending.
We score 16 corresponding joints.
MPJPE, Root ADE, and LPE use a single rigid fit over the clip with scale preserved.
PA-MPJPE and GA-MPJPE follow Sec.~\ref{sec:supp_evaluation}.
Skating and penetration use a separate floor anchor from the measured initial camera height.
We omit FID and retrieval because the TMR mapping is unverified.
ReViV pretraining includes Nymeria, with unknown test overlap.

\subsection{EgoControl on Cosmos3-Edge}
\label{sec:supp_egocontrol}
EgoControl~\cite{egocontrol} uses a $96\times138$ pose sequence encoding head and pelvis transforms relative to the previous frame, and all other joints relative to the current pelvis.
Video tokens attend to pose tokens at seven Edge layers and receive global pose modulation.
Starting from the Phase~1 EMA backbone, we train the pose modules and inherited rank-16 LoRA ($\alpha=32$) on M2V alone (200{,}000 updates, global batch 32, initial learning rates $8\times10^{-5}$ and $2\times10^{-5}$, respectively).
Final EMA inference uses 35 UniPC steps, video shift 10, and image guidance 2 in EgoControl's native parameterization, retaining motion in both passes.

\subsection{Direct Cosmos3-Edge Fine-Tuning}
\label{sec:supp_direct_cosmos}
We start from the released Cosmos3-Edge checkpoint~\cite{nvidia2026cosmos3}
and feed human motion in place of camera actions through its native action stream.
We replace the camera-action input and output projections with freshly initialized
motion projections and train them alongside rank-16 generator LoRA ($\alpha=32$).
Each frame contributes one 283-D body-motion token, zero-padded to 288 channels.
A separate observed prefix token encodes the centered neutral skeleton. We train for 200{,}000 updates with a global batch of 32 and initial learning rates
of $2\times10^{-5}$ for LoRA and $8\times10^{-5}$ for the new projections.

\begin{figure*}[t]
    \centering
    \includegraphics[width=\textwidth]{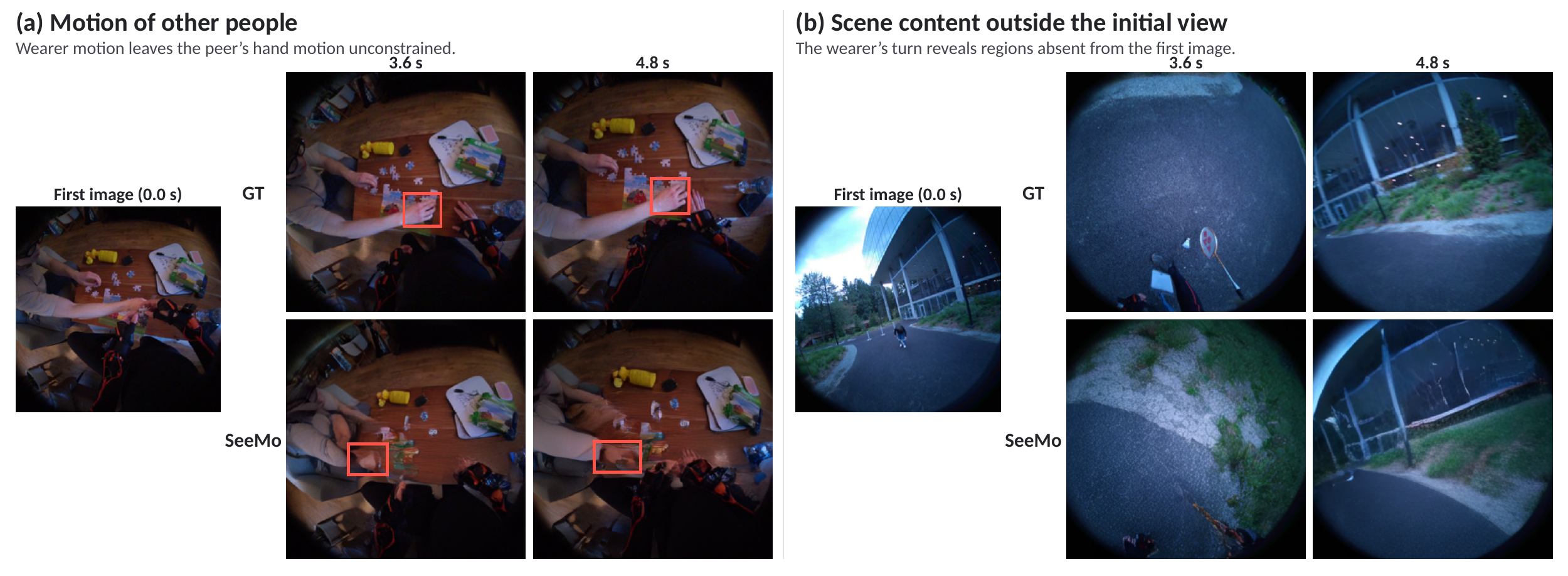}
    \caption{
    \textbf{Limitations of motion-conditioned egocentric video generation.}
    SeeMo takes the first RGB frame and the wearer's ground-truth motion as input.
    Each panel shows the first frame and compares ground-truth and generated frames at 3.6 and 4.8\,s.
    \textbf{(a) Motion of other people.}
    The wearer's motion leaves the other person's actions unconstrained, and the generated hand motion differs from the ground truth (red boxes).
    \textbf{(b) Scene content outside the initial view.}
    As the wearer turns and looks down, SeeMo synthesizes regions unseen in the first frame, resulting in a scene that differs from the ground truth.
    }
    \label{fig:suppl_limitations}
\end{figure*}

\section{Temporally Local Grouped Attention Benchmarks}
\label{sec:supp_tlg_benchmarks}

\paragraph{Benchmark setup.}
We compare grouped attention with explicit dense masked attention on an NVIDIA H200, using the same temporal attention edges, BF16 precision, and a fixed bidirectional EMA checkpoint at 100k updates.
For 97-frame clips, grouping replaces a $1{,}697\times1{,}697$ attention matrix with 25 padded $68\times68$ blocks.
We measure synchronized wall time and peak PyTorch allocation.
The attention-only results in the main paper use batch size~1, measuring the forward pass for speedup and forward plus backward for peak memory.

\paragraph{Full-model results.}
At batch size~16, grouping cuts forward-plus-backward time from 1.38 to 1.14\,s for V2M and from 1.38 to 1.13\,s for M2V, reducing peak allocation by $14.6\%$ and $15.0\%$, respectively.
With 35-step UniPC at CFG~1, V2M latent sampling drops from 15.67 to 12.94\,s and M2V from 16.10 to 13.43\,s, excluding VAE decoding and input I/O.

\section{Additional Qualitative}
\label{sec:supp_qualitative}

\paragraph{Text-guided motion reconstruction.}
In Fig.~\ref{fig:suppl_resolve_ambiguity}, the video shows the wearer's surroundings and some upper-body activity, with limited evidence about lower-body posture.
The ground-truth caption provides a cue about posture at inference. With the video, body shape, and sampling seed fixed, both predictions shift from standing to seated poses closer to the reference motion.

\paragraph{Motion-conditioned video generation.}
In Fig.~\ref{fig:supp_same_image_diff_motion}, we keep the initial RGB frame, body shape, and video noise fixed across four generations and vary the input motion sequence.
The forward-step condition ends with a view toward the sofa, and the seated motions produce different changes in camera tilt and viewing direction within the same room.

\section{Limitations.}
Figure~\ref{fig:suppl_limitations} illustrates two limitations of conditioning egocentric video generation on the first RGB frame and the wearer's body motion. First, the wearer's motion provides no direct information about how other people move. In Fig.~\ref{fig:suppl_limitations}(a), SeeMo fails to reproduce the other person's hand movement as they reach across the puzzle. Second, changes in viewpoint can expose parts of the scene that are absent from the first frame. In Fig.~\ref{fig:suppl_limitations}(b), SeeMo must synthesize the newly visible surroundings as the wearer turns and looks down, and the resulting scene differs from the ground truth.

\end{document}